\pdfoutput=1
\documentclass[letterpaper]{article}
\usepackage{aaai2027}
\usepackage[hyphens]{url}
\usepackage{graphicx}
\usepackage{natbib}
\usepackage{caption}
\usepackage{algorithm}
\usepackage{algorithmic}
\usepackage{booktabs}
\usepackage{amsmath,amssymb,bm}
\usepackage{multirow}

\title{Beyond Structural Preservation: Semantic Representation Alignment for Adversarially Robust Diffusion Image Editing}
\author{Zhenbang Peng, Jianqi Chen, Jinxi Ye, Zhenwei Shi, Zhengxia Zou\corresponding}
\affiliations{
    Department of Aerospace Intelligent Science and Technology,\\
    School of Astronautics, Beihang University, Beijing 100191, China\\
    State Key Laboratory of Virtual Reality Technology and Systems, Beihang University, Beijing 100191, China\\
    \{pengzhenbang, cjqchenjianqi, 21376372, shizhenwei, zhengxiazou\}@buaa.edu.cn
}

\begin{document}
\maketitle

\begin{abstract}
Diffusion-based image editors are vulnerable to imperceptible malicious perturbations in the source image,
which can trigger an unintended edit or produce semantically implausible content.
Existing adversarial-training defenses primarily stabilize the structure of intermediate features or outputs to improve robustness.
However, we show that structural preservation alone is insufficient.
A model can retain plausible feature structure while misinterpreting object identity, visual attributes, or instruction grounding, a failure we term \emph{semantic drift}.
To address this failure, we propose Semantic Representation Alignment (SRA),
a robustness-driven adversarial training method that stabilizes the semantic representations of diffusion models against perturbations.
Specifically, we observe that pretrained visual encoders provide a high-quality semantic representation space that faithfully captures semantic drift,
enabling direct semantic alignment to reduce this drift.
We then project intermediate diffusion features from both the clean- and adversarial-conditioned forward passes into this semantic space and align them with a reference semantic representation.
In this way, SRA complements current structure-preserving adversarial training methods by directly addressing the semantic failures that they leave unresolved.
Experiments show that SRA at least improves the average CLIP-based editing score by $22.9\%$ and reduces FID and clean-to-perturbed perceptual deviation (LPIPS) by at least $9.1\%$ relative to the current adversarial-training baselines.
A separate CLIP-based diagnostic further reports a $43.8\%$ reduction in projected semantic drift within the edit region, directly supporting the intended effect of semantic alignment.
\end{abstract}

\begin{figure*}[t]
\centering
\includegraphics[width=0.90\textwidth]{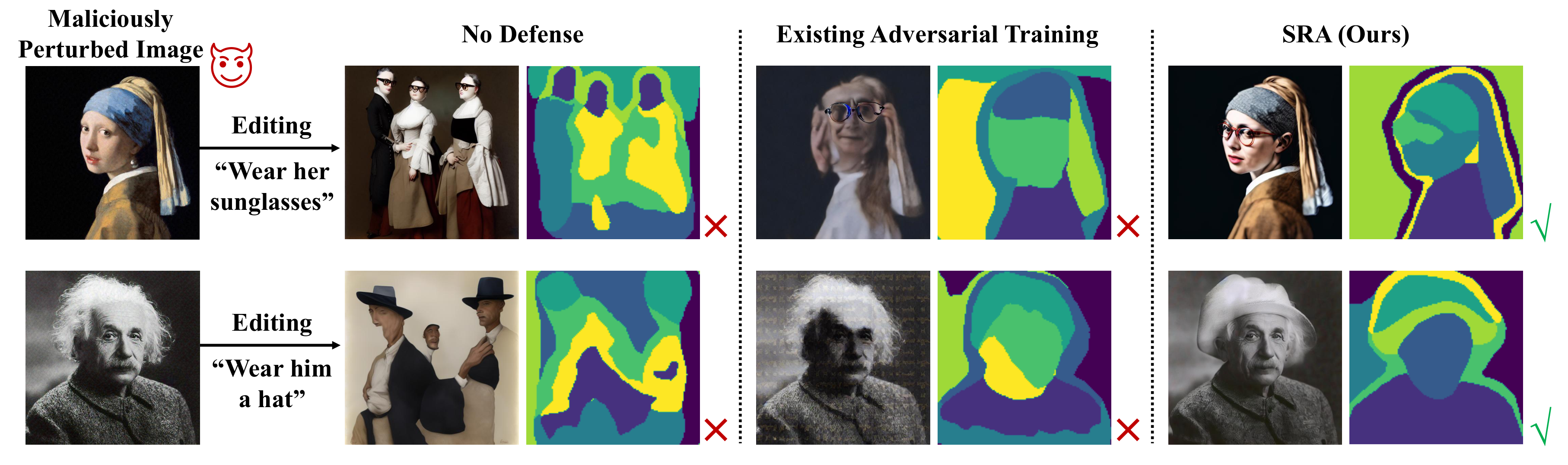}
\caption{Motivating examples under imperceptible adversarial perturbations.
Without defense (left), diffusion editors produce corrupted outputs under malicious perturbations.
An adversarially trained baseline (middle) restores plausible feature structure yet mistakenly replaces the source identity or introduces artifacts,
showing that structure alone does not ensure semantic fidelity.
SRA (right) better preserves the source identity while executing the requested edit.}
\label{fig:intro-example}
\end{figure*}

\section{Introduction}
\label{sec:introduction}

Diffusion-based image editing has made visual content modification accessible through a source image and a natural-language instruction without manual operations in professional software~\cite{rombach2022high,brooks2023instructpix2pix,hertzprompt,cao2023masactrl,tumanyan2023plug,zhang2023magicbrush,huihq,huang2025diffusion}.
However, this convenience also exposes a reliability risk: an imperceptible malicious perturbation injected into the source image can make an editor ignore the instruction,
modify the wrong region, or generate implausible content~\cite{salman2023raising,liang2023adversarial,liang2023mist,wang2024simac}.
Robust editing is therefore urgently required,
where the model needs to preserve the source content while executing the requested modification under malicious perturbations.

Existing defenses follow two main routes.
Purification methods mainly add diffusion noise to a perturbed image and reconstruct it through a reverse process,
removing part of the perturbation before editing~\cite{nie2022diffusion,cao2023impress,zhao2024can}.
Although effective, repeated forward--reverse sampling increases inference cost and leaves the downstream editor unchanged,
which can leave vulnerabilities to adaptive attacks.
Training-time diffusion defenses instead update the model with robustness-oriented objectives: ATDiff reduces the training--inference distribution mismatch through distributionally robust optimization
~\cite{wangimproved}, whereas ATDM enforces perturbation-equivariant diffusion
dynamics~\cite{rosaria2025adversarial}.
By preserving the spatial structure in the intermediate feature or output of diffusion models,
they stabilize model behavior and reduce gross distortions in edited images under attack.

However, structural stability of the denoising representations does not guarantee a semantically correct edit.
As shown in Figure~\ref{fig:intro-example}, a structure-preserving adversarially trained baseline can recover a plausible feature layout for the perturbed input yet mistakenly replace the source portrait with an unrelated identity.
We term this failure mode \emph{semantic drift}: a perturbation-induced shift in the semantic content (e.g., object identity, visual attributes, or instruction grounding) encoded by the diffusion model's features.
The failure persists even when the spatial structure of those features remains close to that of the clean input.
This suggests that robust editing must preserve not only feature structure but also the semantic content represented by the features.

To investigate how semantic drift can be mitigated, we examine the diffusion model features through an external semantic lens.
Specifically, we train a lightweight projector to map the denoising-block features into a pretrained visual encoder's representation space.
In this projected space, we find that clean-to-perturbed differences spatially coincide with regions that undergo unintended changes in the final edit,
whereas correctly preserved regions exhibit much smaller differences.
This correspondence makes projected features a more direct diagnostic of semantic editing failure than raw denoising features and motivates alignment in the projected space.

Based on this observation, we propose Semantic Representation Alignment (SRA), an adversarial training method designed to reduce semantic drift.
SRA operates in three steps.
First, we utilize a frozen visual encoder to provide a high-quality semantic representation space,
in which we build a reference semantic representation derived from the source and target images to serve as an edit-aware anchor for the alignment constraints.
Second, we use trainable block-wise projectors to map denoising features from the clean- and adversarial-conditioned forward passes into the semantic space.
Third, we employ multiple alignment regularizers to stabilize the projected semantics around the anchor representation at the token, relational, and cross-view levels.
Together, these components in SRA complement existing adversarial training baselines by reducing the semantic deviations that they leave unresolved.
As shown in the last column of Figure~\ref{fig:intro-example},
the SRA-enhanced editor produces a more semantically faithful edit for the same perturbed input.

Our contributions are summarized as follows:
\begin{enumerate}
    \item We characterize \emph{semantic drift},
    an editing-specific failure in which perturbations corrupt the semantic content of denoising features even when their spatial structure remains stable,
    leading to incorrect source preservation or instruction execution.
    \item We propose SRA, a robustness-driven adversarial training method that addresses semantic drift by aligning the projected clean and adversarial denoising-block representations with a semantic anchor.
    \item Experiments show that SRA complements existing baselines by addressing the semantic drift failure.
    Relative to current diffusion adversarial training methods, it at least improves CLIP-based edit scores by $22.9\%$, the perceptual scores (FID, LPIPS) by $9.1\%$,
    and lowers projected semantic drift within the edit region by $43.8\%$.
\end{enumerate}

\begin{figure*}[t]
    \centering
    \includegraphics[width=0.98\textwidth]{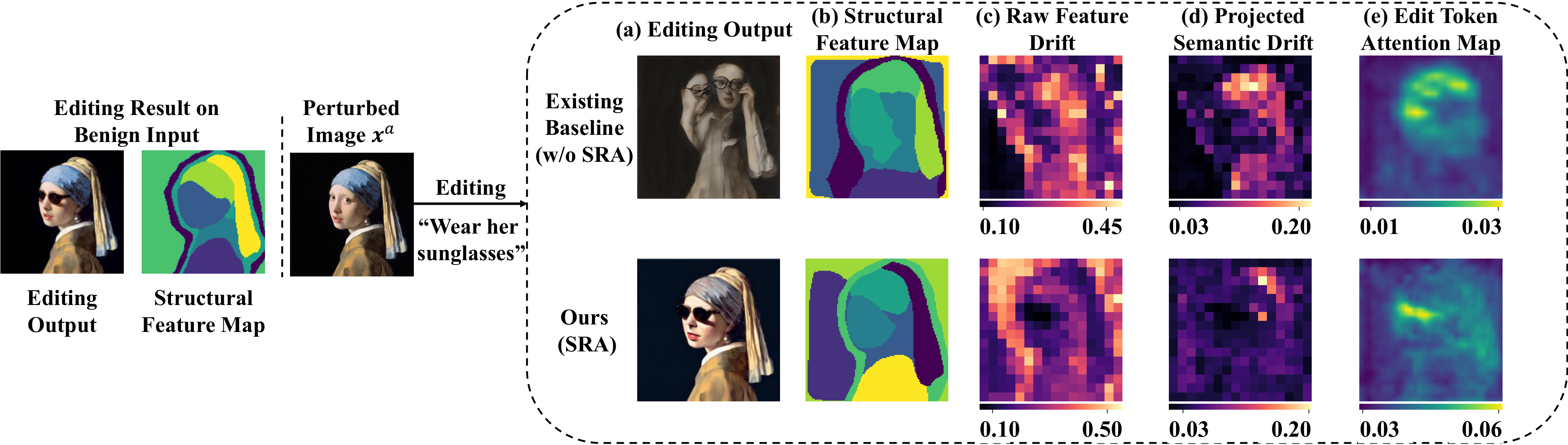}
    \caption{Semantic-drift diagnosis under adversarial perturbations.
    Panels show (a) editing outputs, (b) aggregated structural feature maps following LIME~\cite{simsar2025lime},
    clean-to-perturbed deviations (c) in the raw feature space and (d) after projection into CLIP space,
    and (e) edit-token cross-attention maps following DAAM~\cite{tang2023daam}.
    Benign references are shown on the left.
    For the baseline (top), identity replacement in (a) occurs despite feature structure resembling the benign reference in (b).
    Meanwhile, deviations in (c) spread across edit-relevant and irrelevant regions, limiting diagnosis in the raw feature space.
    We therefore project the denoising-block features into CLIP space to examine this semantic failure.
    The pronounced facial deviation in (d), together with dispersed attention in (e), coincides with identity replacement.
    SRA (bottom) reduces projected deviation in (d), concentrates attention on the target region in (e), and preserves source identity in (a).}
    \label{fig:semantic_drift_illustration}
\end{figure*}
\section{Related Works}

\paragraph{Adversarial Training in General Vision Tasks.}
Adversarial training has been widely studied in image classification,
segmentation, and vision--language models.
Representative methods improve robustness transfer or generalization
~\cite{liu2023twins,zhu2023improving}, tune selected modules
~\cite{li2024asam}, denoise adversarial features~\cite{xie2019feature},
preserve latent representations during adversarial fine-tuning~\cite{suzuki2023adversarial},
or adversarially fine-tune vision-language embeddings~\cite{schlarmann2024robust}.
Some structure-aware variants further constrain inter-sample geometry or topology in representation space
~\cite{miao2024effective,kuang2024topology,mi2024topology}.
These studies establish the importance of stable intermediate representations,
but their objectives target discriminative or multimodal prediction rather than model the semantic consistency requirements (e.g., source preservation or instruction grounding) specific to image editing.

It should be noted that some methods employ the idea of adversarial training to improve the generation quality of diffusion models~\cite{kong2024act,yang2024structure}.
However, they are not designed for enhancing the robustness of diffusion models.
Accordingly, our empirical comparison focuses on adversarial-training methods that explicitly address the threat from adversarial perturbations.
\paragraph{Robustness of Diffusion Models and Image Editors.}
Robust diffusion editing has been approached from both input defense and adversarial training.
Purification methods preprocess adversarial inputs before passing them to a fixed editor~\cite{nie2022diffusion,zhao2024can,cao2023impress},
while robustness-driven adversarial training instead fine-tunes the diffusion model to improve resistance to adversarial perturbations.
ATDiff reduces the training--inference mismatch under a distributionally robust objective~\cite{wangimproved},
while ATDM preserves diffusion-flow equivariance~\cite{rosaria2025adversarial}.
These methods improve robustness by making structural stability an explicit training objective at multiple levels,
but they do not explicitly constrain perturbation-induced changes in encoded semantic content.
SRA differs from the above adversarial-training baselines by focusing on the remaining semantic drift failure.
It provides a targeted diagnosis and complements current baselines by explicitly stabilizing the representation of denoising-block features in a semantic space.

\begin{figure*}[t]
    \centering
    \includegraphics[width=0.86\textwidth]{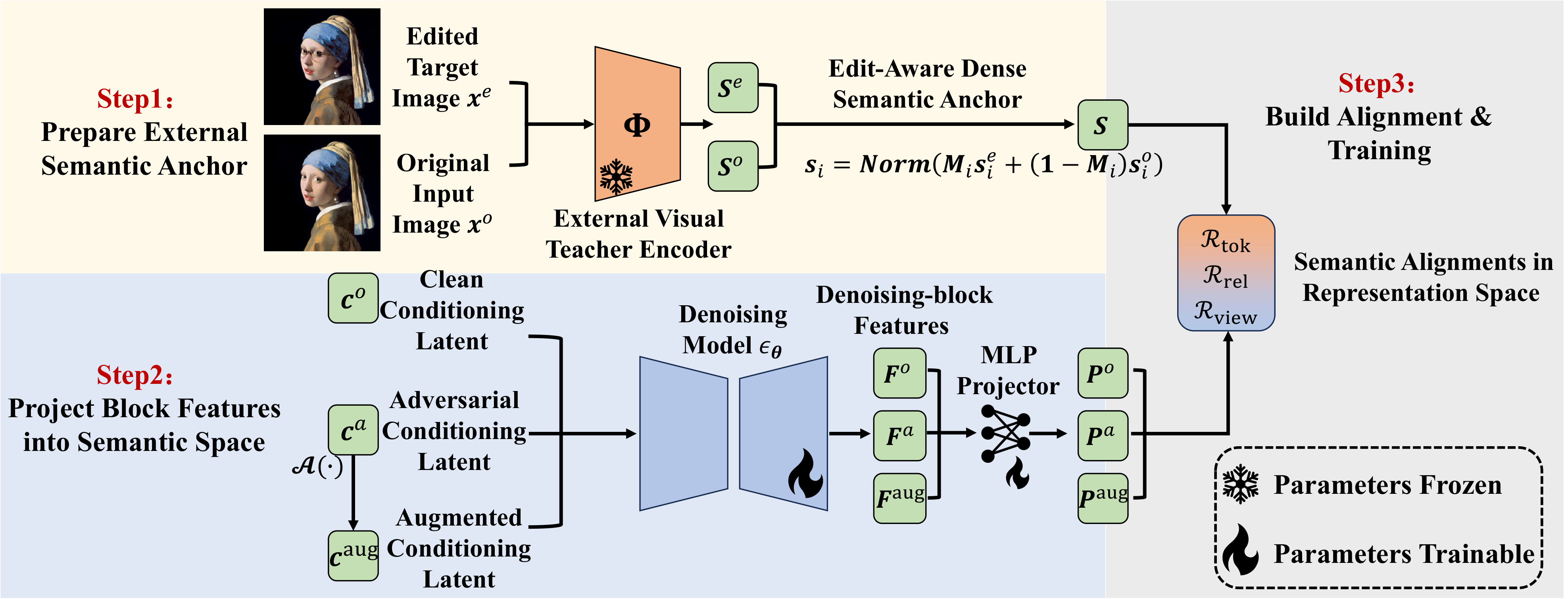}
    \caption{Overview of SRA.
    \textbf{Step 1} combines source and target tokens to form an edit-aware semantic anchor.
    \textbf{Step 2} constructs forward passes conditioned on clean, adversarial, and augmented latents,
    and maps selected denoising-block features into the encoder representation space through trainable block-wise projectors.
    \textbf{Step 3} optimizes anchor-based semantic alignment jointly with the adversarial-training objective.
    The pretrained visual encoder remains frozen throughout training.}
    \label{fig:sra_framework}
\end{figure*}

\section{Methodology}
\label{sec:methodology}

We first introduce the standard and adversarial training objectives for robust instruction-guided diffusion editing,
which serve as the basis for SRA.
We then diagnose the semantic drift failure of existing adversarial-training baselines and motivate the proposed SRA method.
Finally, we present the SRA method in detail.

\subsection{Preliminaries}
\label{subsec:preliminary}

Typically, an instruction-guided latent diffusion editor edits a source image $\bm{x}^{o}$ according to an instruction text $y$.
It encodes $\bm{x}^{o}$ into a conditioning latent $\bm{c}^{o}=E(\bm{x}^{o})$,
and the denoising model $\epsilon_{\theta}$ predicts the noise added to the noisy latent of the intended edit result $\bm{x}^{e}$,
while conditioning on $\bm{c}^{o}$ and the instruction text embedding.
Standard training minimizes the denoising loss
\begin{equation}
\hat{\boldsymbol{\epsilon}}^{o}=\epsilon_{\theta}([\boldsymbol{z}_t;\boldsymbol{c}^{o}],t,y),
\qquad
\mathcal{L}_{\mathrm{clean}}=\lVert \hat{\boldsymbol{\epsilon}}^{o}-\boldsymbol{\epsilon}\rVert_2^2,
\label{eq:clean}
\end{equation}
where $\boldsymbol{z}_t$ is the noisy latent at timestep $t$,
obtained by adding noise $\boldsymbol{\epsilon}$ to $E(\bm{x}^{e})$,
and $[\cdot;\cdot]$ denotes concatenation.

To improve robustness against adversarial attacks,
existing adversarial training baselines construct an additional adversarial condition latent $\bm{c}^{a}$ and minimize the adversarial loss:
\begin{equation}
\hat{\boldsymbol{\epsilon}}^{a}
=
\epsilon_{\theta}([\boldsymbol{z}_{t};\boldsymbol{c}^{a}],t,y),
\qquad
\mathcal{L}_{\mathrm{adv}}
=
\|\hat{\boldsymbol{\epsilon}}^{a}-\boldsymbol{\epsilon}\|_2^2.
\label{eq:adv}
\end{equation}
Depending on the baseline, this objective may also include structure-consistency regularizers, denoted collectively by $\mathcal{R}_{\mathrm{str}}$,
that match pairwise spatial-feature relations, attention maps, and output similarity between the clean and adversarially perturbed forward passes\footnote{Detailed definitions are given in Appendix~\ref{subsec:supp_aux_regularizers} of the supplementary material.}.
These regularizers help preserve the spatial structure of the extracted features and attention maps,
but do not specify whether the aligned features retain the correct semantic content.
This motivates our SRA method below, which provides additional alignments on semantic representations.

\subsection{Diagnosis of Semantic Drift}
\label{subsec:semantic-drift-analysis}

We analyze semantic drift by comparing denoising features extracted from matched clean and perturbed inputs.
A natural approach is to directly compare the denoising features of clean and perturbed inputs.
However, we find this comparison largely uninformative.
As shown in the third column within the dashed box of Figure~\ref{fig:semantic_drift_illustration},
the drift is distributed across the entire spatial feature map,
covering both foreground and background regions,
which provides limited intuition about where and how semantic drift occurs.

To obtain a more interpretable diagnosis,
we compare the clean--perturbed pair by projecting the raw diffusion features into an external representation space.
We choose the CLIP~\cite{radford2021learning} feature space due to its strong semantic understanding capability.
Specifically, we train lightweight projectors on clean samples to bridge the diffusion and CLIP feature spaces.
Given clean images, we first encode them into latent diffusion features and then optimize the projectors to align the projected diffusion features with the corresponding CLIP image features.
After training, we apply the projector to diffusion features extracted from both clean and perturbed images,
thereby mapping them into the CLIP representation space.
We then compute a projected semantic drift map by aggregating the point-wise cosine distance between the clean and perturbed projected features.

The visualization results in the fourth column within the dashed box of Figure~\ref{fig:semantic_drift_illustration}
show that this semantic space provides a clearer distinction between the successful editing case and editing failures from existing methods.
In particular, the drift pattern aligns with the observed editing failures in two ways.
First, drift appears in regions that should be preserved but are mistakenly altered,
such as the yellow-clothing region in the failed case.
More tellingly, within the intended edit region,
the baseline shows larger drift where the edited output produced from the perturbed input deviates from the instruction (e.g., the face region in the failed case).
In contrast, regions that are correctly preserved show less projected deviation from their clean counterparts.

We also aggregate cross-attention maps for the edit token following DAAM~\cite{tang2023daam} to further characterize the semantic drift.
As shown in the last column of Figure~\ref{fig:semantic_drift_illustration},
for the failed baseline edit, attention is dispersed and shifted away from the target region,
coinciding with identity replacement and incorrect glasses placement.
For the successful edit, attention remains concentrated on the intended region.
Overall, the agreement between projected deviation, attention localization, and visible editing failures supports the use of the external semantic space as a diagnostic proxy.
This motivates the method introduced below,
in which we constrain drift within such semantically meaningful spaces
to improve the robustness of diffusion-based editing and address the
failure cases shown in Figure~\ref{fig:intro-example}.

\subsection{Semantic Representation Alignment}
\label{subsec:sra}

Motivated by representation-alignment objectives in diffusion training~\cite{yurepresentation,tian2026u},
SRA uses a frozen visual encoder to define the semantic representation space and adapts anchor-based representation alignment to adversarially robust editing.
Figure~\ref{fig:sra_framework} summarizes the method in three steps.
In Step~1, SRA constructs an edit-aware anchor that specifies the desired semantic content at each spatial location.
In Step~2, block-wise projectors map denoising features in the forward passes under clean, adversarial, and augmented condition latents into the anchor space.
In Step~3, the projected features are aligned with the anchor while the editor is optimized with the adversarial-training objective.
The anchor thus provides a common semantic target for all conditioned forward passes.

\paragraph{Step 1: Building an Edit-Aware Semantic Anchor.}
Let $\Phi(\cdot)$ be a frozen visual encoder with a semantically organized representation space learned from large-scale, diverse visual data,
from which we extract spatially resolved features\footnote{Different visual encoders are analyzed in Appendix~\ref{subsec:supp_teacher_space}.}.
We use $\bm{S}=\Phi(\bm{x})\in\mathbb{R}^{N\times d}$ to denote the encoder output,
and for the source and target images, define $\bm{S}^{o}=\Phi(\bm{x}^{o})$ and $\bm{S}^{e}=\Phi(\bm{x}^{e})$, with $\bm{S}^{o},\bm{S}^{e}\in\mathbb{R}^{N\times d}$.
After resizing an automatically generated binary edit mask $\bm{M}$ to the encoder token grid with nearest-neighbor interpolation (Appendix~\ref{subsec:supp_mask_construction}), SRA forms the anchor at location $i$ using Eq.~\ref{eq:dense-anchor}:
\begin{equation}
\bm{s}_{i}=
M_i\bm{s}^{e}_{i}+(1-M_i)\bm{s}^{o}_{i},
\quad \bm{S}=[\bm{s}_1,\ldots,\bm{s}_N]^{\top}.
\label{eq:dense-anchor}
\end{equation}
Here, $M_i\in\{0,1\}$ is the resized binary mask value at token $i$.
This construction uses source-image semantics to supervise locations that should be preserved
and target-image semantics to supervise locations that should be edited.

\begin{figure*}[t]
\centering
\includegraphics[width=0.8\textwidth]{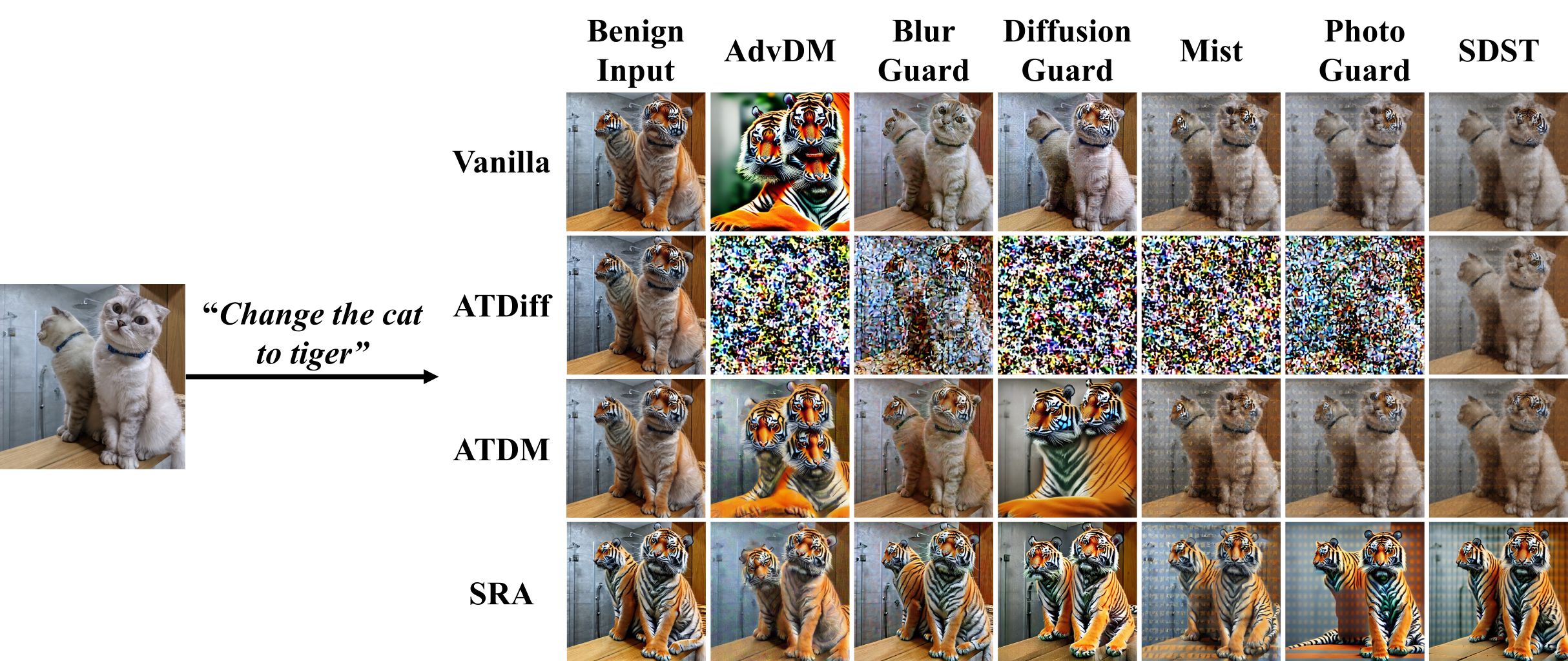}
\caption{Qualitative comparison under clean and perturbed inputs.
SRA follows the instruction more consistently while preserving source content under attack.
In the cat-to-tiger example, SRA edits both the cat and its reflection, whereas competing methods often under-edit, over-edit, or introduce artifacts.}
\label{fig:experiments-comparison_vis}
\end{figure*}

\paragraph{Step 2: Projecting Features from Multiple Conditioned Forward Passes into the Semantic Space.}
In addition to the clean forward pass conditioned on $\bm{c}^{o}$
(Eq.~\ref{eq:clean}),
we follow PGD-based adversarial training baselines~\cite{madry2018towards} and construct an adversarial forward pass conditioned on $\bm{c}^{a}$,
whose denoising loss is given in Eq.~\ref{eq:adv}.
We also obtain a complementary view of the perturbed condition by decoding and re-encoding $\bm{c}^{a}$ with the diffusion editor's frozen VAE encoder and decoder:
\begin{equation}
\bm{c}^{\mathrm{aug}}=\mathcal{A}(\bm{c}^{a}).
\label{eq:augmentation}
\end{equation}
Here, $\mathcal{A}(\bm{c}^{a})=E(D(\bm{c}^{a}))$ denotes the frozen VAE round trip.
This transformation changes the latent realization while retaining the perturbation-induced bias,
thereby providing a complementary view of the same perturbed source\footnote{Appendix~\ref{subsec:supp_augmentation_analysis} provides an empirical analysis.}.
For each forward pass $b\in\{o,a,\mathrm{aug}\}$ and each selected denoising block,
let $\bm{F}^{b}\in\mathbb{R}^{C\times H\times W}$ denote its feature tensor (with the block index omitted for brevity).
A lightweight block-wise projector $g$ maps the feature into the encoder representation space:
\begin{equation}
\bm{P}^{b}=g(\bm{F}^{b}),
\quad \bm{P}^{b}\in\mathbb{R}^{N\times d}.
\label{eq:projected-feature}
\end{equation}

\paragraph{Step 3: Adversarial Training with Semantic Alignments.}
We first define the token-wise cosine alignment cost for token matrices
$\bm{P},\bm{S}$:
\begin{equation}
\operatorname{Sim}(\bm{P},\bm{S})=
\sum_i\left[1-\bm{p}_i^{\top}\bm{s}_i\right],
\label{eq:token-operator}
\end{equation}
where $\bm{p}_i$ and $\bm{s}_i$ are $\ell_2$-normalized token vectors.
The outer mini-batch average is omitted.
We use nonnegative forward-pass weights $\alpha_b$ to control the contribution of each condition and summarize the token-level alignment as:
\begin{equation}
\mathcal{R}_{\mathrm{tok}}=
\sum_{b\in\{o,a,\mathrm{aug}\}}
\alpha_b\,\operatorname{Sim}(\bm{P}^{b},\operatorname{sg}(\bm{S})),
\label{eq:token-loss}
\end{equation}
where $\operatorname{sg}(\cdot)$ stops gradients through its argument. This term aligns the semantics of each forward pass with the anchor
at corresponding spatial locations.

$\mathcal{R}_{\mathrm{tok}}$ places the projected diffusion features and encoder features on the same $N$ spatial locations,
but their token embeddings need not match exactly because the two networks differ in resolution, receptive field, and downsampling operations.
Previous studies found that relation-based representation transfer can preserve pairwise geometry similarity without requiring equality of individual embeddings~\cite{park2019relational,tung2019similarity,yang2022cross}.
Motivated by these findings, we therefore supplement token-wise alignment with a relation-level term.
For a token matrix $\bm{X}$,
let $\mathcal{Q}(\bm{X})\in\mathbb{R}^{N\times N}$ denote the row-stochastic matrix obtained by computing pairwise token cosine similarities,
masking the diagonal, and applying a row-wise softmax.
For row-stochastic matrices $\bm{A}$ and $\bm{B}$,
we define the row-wise Jensen--Shannon divergence as
$\operatorname{JS}(\bm{A}\|\bm{B})
=\sum_i\operatorname{JS}(\bm{a}_{i,:}\|\bm{b}_{i,:})$.
The relation-level alignment term is
\begin{equation}
\mathcal{R}_{\mathrm{rel}}=
\sum_{b\in\{o,a,\mathrm{aug}\}}\alpha_b\,
\operatorname{JS}\left(
\mathcal{Q}(\bm{P}^{b})\,\|\,
\operatorname{sg}(\mathcal{Q}(\bm{S}))
\right).
\label{eq:semantic-relations-loss}
\end{equation}
By aligning the semantic relations among tokens in Eq.~\ref{eq:semantic-relations-loss}, $\mathcal{R}_{\mathrm{rel}}$ provides an auxiliary term that relaxes the need for point-wise equality.

The two anchor-based terms, $\mathcal{R}_{\mathrm{tok}}$ and $\mathcal{R}_{\mathrm{rel}}$, constrain each conditioned forward pass against the teacher representation but do not directly enforce agreement between the adversarial and augmented views.
We therefore add $\mathcal{R}_{\mathrm{view}}$ to align these two parameterizations of the same perturbed source:
\begin{equation}
\mathcal{R}_{\mathrm{view}}
=\operatorname{Sim}(\bm{P}^{a},\bm{P}^{\mathrm{aug}})
+\operatorname{JS}\left(
\mathcal{Q}(\bm{P}^{a})\,\|\,
\mathcal{Q}(\bm{P}^{\mathrm{aug}})
\right).
\label{eq:view-loss}
\end{equation}
Together, $\mathcal{R}_{\mathrm{tok}}$, $\mathcal{R}_{\mathrm{rel}}$,
and $\mathcal{R}_{\mathrm{view}}$ constrain local token semantics,
spatial semantic relations, and cross-view consistency, respectively.
We combine them as
\begin{equation}
\mathcal{L}_{\mathrm{sra}}=
\lambda_{\mathrm{tok}}\mathcal{R}_{\mathrm{tok}}+
\lambda_{\mathrm{rel}}\mathcal{R}_{\mathrm{rel}}+
\lambda_{\mathrm{view}}\mathcal{R}_{\mathrm{view}}.
\label{eq:sra-loss}
\end{equation}

During fine-tuning, $\mathcal{L}_{\mathrm{sra}}$ is optimized jointly with the basic losses in Section~\ref{subsec:preliminary}.
The complete objective, adversarial-condition construction, and hyperparameter settings are provided in the supplementary material.

\section{Experiments}
\label{sec:experiments}

We compare SRA with robustness-driven adversarial-training baselines across three instruction-guided editors and six perturbation methods, examine regularizers developed outside diffusion adversarial training, and ablate the semantic-alignment terms.
The Appendix provides additional implementation details and results.

\subsection{Experimental Setup}
\label{subsec:settings}

\paragraph{Editing Models and Data.}
We evaluate SRA on three instruction-guided editing models:
InstructPix2Pix~\cite{brooks2023instructpix2pix}, MagicBrush~\cite{zhang2023magicbrush}, and HQ-Edit~\cite{huihq}.
Each editor is fine-tuned on 1,000 samples from the InstructPix2Pix training set~\cite{brooks2023instructpix2pix,instructpix2pix-1000-samples},
with images center-cropped to $512\times512$.
Evaluation is conducted on PIE-Bench~\cite{ju2023pnp}.

\paragraph{Perturbation Protocol.}
For each editing model, we generate the perturbed inputs with six methods:
AdvDM~\cite{liang2023adversarial}, PhotoGuard~\cite{salman2023raising}, Mist~\cite{liang2023mist}, SDST~\cite{xue2023toward}, BlurGuard~\cite{kim2026blurguard}, and DiffusionGuard~\cite{choi2025diffusionguard}.
All perturbations satisfy an $\ell_\infty$ budget of at most $8/255$ for pixel values normalized to $[0,1]$.
These six attacks generated from the pretrained checkpoints; Appendix~\ref{subsec:supp_adaptive_attacks} reports an additional adaptive evaluation.
Unless stated otherwise, results are averaged across the three models and six perturbation methods.

\paragraph{Implementation Details.}
All compared adversarial-training methods are allowed to fine-tune the editing models for 60 epochs with a learning rate of $5\times10^{-5}$ on one RTX 4090.
We report averages over three fixed random seeds.
For SRA, we choose CLIP, DINOv3~\cite{simeoni2025dinov3}, and ResNet101~\cite{he2016deep} as the pretrained visual encoders.
The results on DINOv3 are reported below.

\paragraph{Metrics.}
We use four metrics to evaluate the robustness and editing fidelity of the compared methods under perturbations.
CLIP-D~\cite{gal2022stylegan,brooks2023instructpix2pix} measures directional consistency between the requested and generated edits, whereas CLIP-SD~\cite{peng2026proactive} jointly evaluates edit success and source-content preservation.
FID~\cite{heusel2017gans} measures the distributional discrepancy between the clean source images and edited outputs as a distribution-level image-quality measure.
LPIPS~\cite{zhang2018unreasonable} measures the discrepancy between outputs produced from matched clean and perturbed inputs and therefore reflects output stability across perturbations.
Higher CLIP-D and CLIP-SD are preferred, whereas lower FID and LPIPS indicate better performance.

\subsection{Comparison with Adversarial Training Baselines}
\label{subsec:comparative}

\begin{table}[t]
\centering
\small
\setlength{\tabcolsep}{7.4pt}
\begin{tabular}{lcccc}
\toprule
Method & CLIP-D $\uparrow$ & CLIP-SD $\uparrow$ & FID $\downarrow$ & LPIPS $\downarrow$ \\
\midrule
Vanilla & \underline{0.1028} & 0.8786 & \underline{77.94} & 0.5308 \\
ATDiff & 0.0763 & 0.4279 & 202.31 & 0.6439 \\
ATDM & 0.0951 & \underline{0.9225} & 78.26 & \underline{0.5071} \\
SRA & \textbf{0.1178} & \textbf{1.1338} & \textbf{71.11} & \textbf{0.4500} \\
\bottomrule
\end{tabular}
\caption{Comparison with robustness-driven adversarial-training baselines, averaged over three editing models and six perturbation methods. The best and second-best results are shown in bold and underlined, respectively.}
\label{tab:comparison_simplified}
\end{table}

We compare SRA with the undefended editor pipeline and two robustness-driven adversarial-training baselines,
ATDiff~\cite{wangimproved} and ATDM~\cite{rosaria2025adversarial}, under the same data and perturbation protocol.
Table~\ref{tab:comparison_simplified} shows that SRA outperforms ATDM, the strongest compared baseline overall, by $23.9\%$ in CLIP-D and $22.9\%$ in CLIP-SD while reducing FID by $9.1\%$ and LPIPS by $11.3\%$.
ATDiff degrades both editability and image quality, suggesting that an adversarial-training objective developed for general diffusion generation does not transfer directly to instruction-guided editing.
ATDM retains stronger editing performance but remains less stable under perturbations.
Taken together, SRA achieves the strongest overall performance among the compared training-based defenses across the edit-aware and perceptual metrics.

Figure~\ref{fig:experiments-comparison_vis} provides qualitative examples consistent with the trends of Table~\ref{tab:comparison_simplified}.
In the cat-to-tiger example, SRA edits both the cat and its reflection while preserving the surrounding scene, whereas competing methods under-edit the source, modify inconsistent regions, or introduce visible artifacts.
\begin{figure}[t]
\centering
\includegraphics[width=0.94\columnwidth]{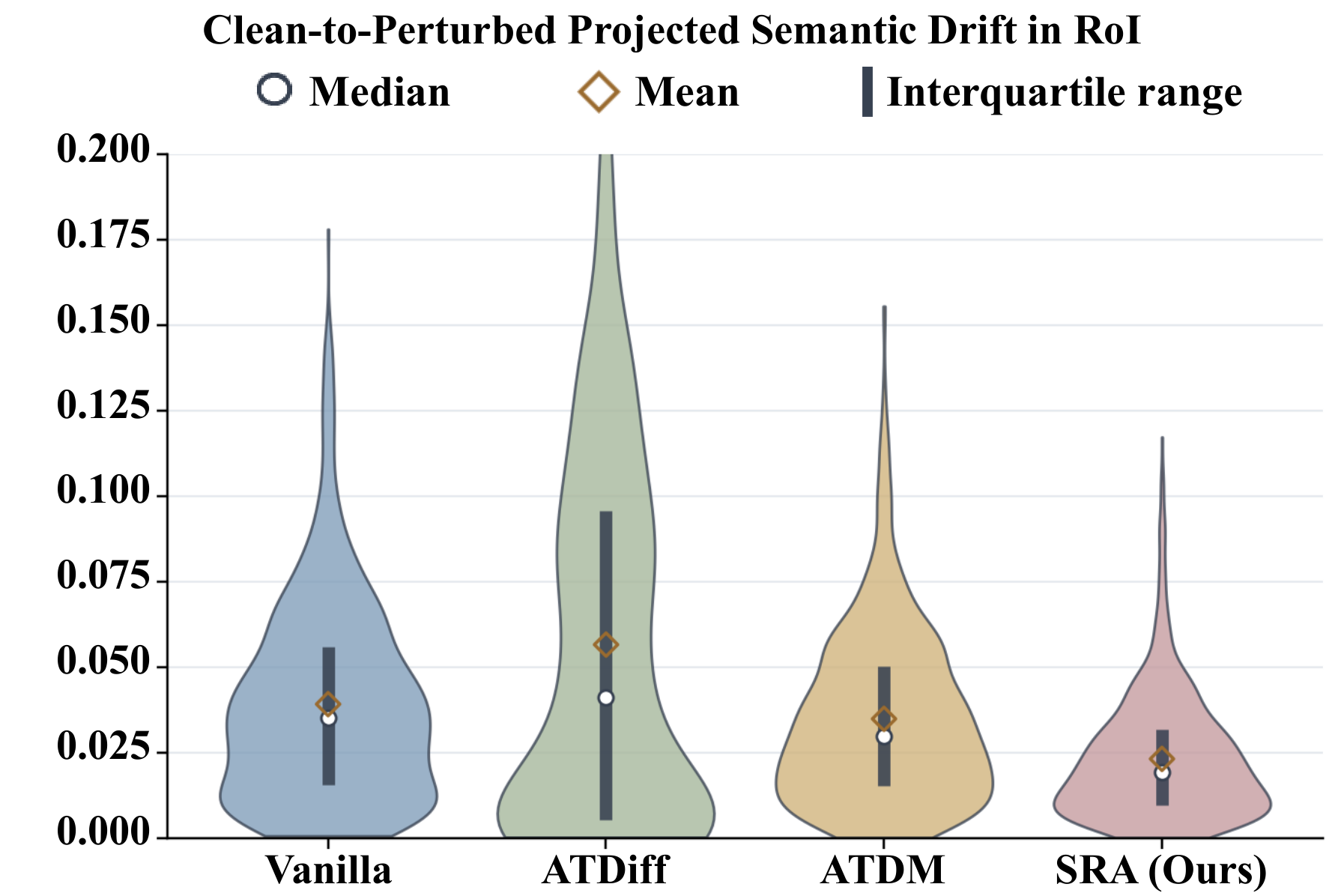}
\caption{Quantitative comparison of clean-to-perturbed projected semantic drift within the edit RoI on PIE-Bench under the diagnostic protocol in Section~\ref{subsec:semantic-drift-analysis}; lower is better.
Each violin plot shows the per-sample distribution (bar: interquartile range; circle: median; diamond: mean); the $y$-axis is truncated for clarity.}
\label{fig:semantic_drift_violin}
\end{figure}

\begin{figure}[t]
\centering
\includegraphics[width=0.94\columnwidth]{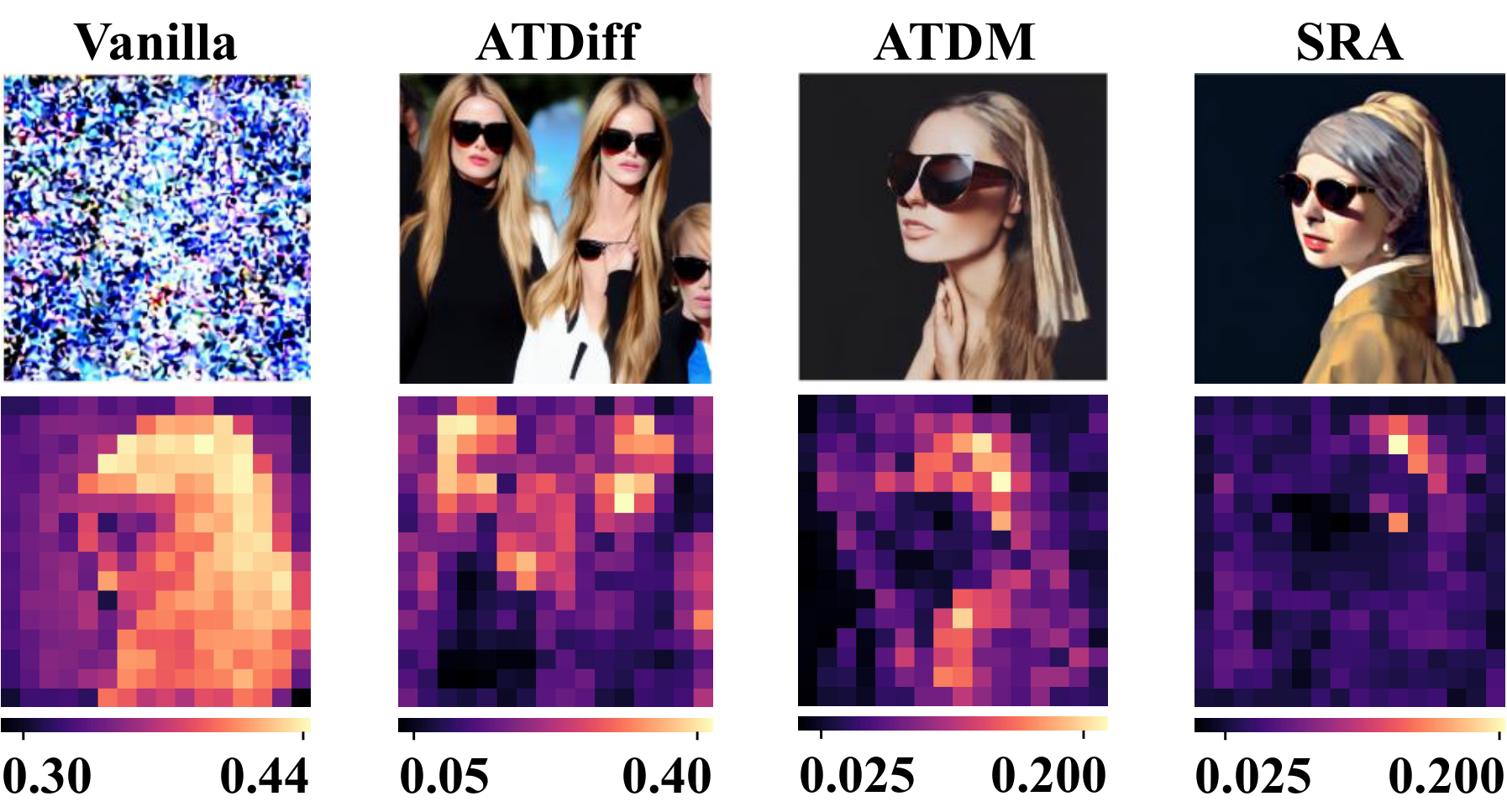}
\caption{Qualitative semantic drift comparison under the diagnostic protocol in Section~\ref{subsec:semantic-drift-analysis} and the setting of Figure~\ref{fig:semantic_drift_illustration}.
SRA reduces clean-to-perturbed drift in the edit region and produces a more semantically faithful edit.}
\label{fig:semantic_drift_vis}
\end{figure}

\paragraph{Does SRA genuinely reduce semantic drift?}
To determine whether the improvements arise from reduced semantic drift rather than generic regularization,
we measure clean-to-perturbed projected drift within the edit RoI using the independently trained CLIP diagnostic described in Section~\ref{subsec:semantic-drift-analysis}.
Figure~\ref{fig:semantic_drift_violin} reports the resulting per-sample distributions on PIE-Bench.
SRA achieves a mean drift of approximately $0.018$, which is $48.6\%$ lower than Vanilla ($0.035$) and $43.8\%$ lower than ATDM ($0.032$).
By comparison, ATDM reduces the mean drift by only $8.6\%$ relative to Vanilla.
SRA also produces the most concentrated distribution and the shortest upper tail,
indicating that large semantic deviations are suppressed more consistently.
Figure~\ref{fig:semantic_drift_vis} provides an illustrative example of the same trend: SRA suppresses the high-drift response in the facial edit region and yields an output closer to the intended identity-preserving edit.
Together with the editing metrics in Table~\ref{tab:comparison_simplified},
these results support the conclusion that SRA improves robustness by stabilizing the semantic content of denoising features.

\subsection{Comparison with Other Regularization Methods}
\label{subsec:other-regularizers}

\begin{table}[!t]
\centering
\small
\setlength{\tabcolsep}{3.0pt}
\begin{tabular}{@{}lcccc@{}}
\toprule
Method & CLIP-D $\uparrow$ & CLIP-SD $\uparrow$ & FID $\downarrow$ & LPIPS $\downarrow$ \\
\midrule
ARREST (SRA adv.) & 0.0895 & \underline{0.8781} & 74.64 & 0.4797 \\
ARREST (ATDiff adv.) & \textbf{0.1209} & 0.6673 & 88.33 & 0.5099 \\
Prompt-to-Prompt & 0.0849 & 0.6399 & \underline{71.80} & \underline{0.4788} \\
Dispersive loss & 0.1067 & 0.8499 & 82.60 & 0.5346 \\
SRA & \underline{0.1178} & \textbf{1.1338} & \textbf{71.11} & \textbf{0.4500} \\
\bottomrule
\end{tabular}
\caption{Average performance over six attacks for other representative regularization methods.}
\label{tab:vs_other_regularization}
\end{table}

We next compare representation constraints and attention-control mechanisms in the same editing setting.
Table~\ref{tab:vs_other_regularization} compares SRA with ARREST~\cite{suzuki2023adversarial},
which constrains latent representations for robust classification;
Prompt-to-Prompt~\cite{hertzprompt}, which controls cross-attention at inference time;
and the dispersive loss~\cite{wang2025diffuse}, which spreads hidden representations in feature space.
Overall, SRA achieves the best CLIP-SD, FID, and LPIPS.
Its CLIP-D is within $2.6\%$ of the best result.
We interpret this small gap in light of CLIP-D's definition: as CLIP-D measures the direction rather than the magnitude of the normalized CLIP-space edit displacement,
a directionally aligned yet excessive edit can score highly~\cite{gal2022stylegan,brooks2023instructpix2pix,peng2026proactive}.
Consistent with this limitation, ARREST (ATDiff adv.) leads in CLIP-D but trails SRA substantially on other source-aware and perceptual metrics.

\subsection{Ablation Study}
\label{subsec:ablation}

\begin{table}[t]
\centering
\small
\setlength{\tabcolsep}{4pt}
\begin{tabular}{lcccc}
\toprule
Method & CLIP-D $\uparrow$ & CLIP-SD $\uparrow$ & FID $\downarrow$ & LPIPS $\downarrow$ \\
\midrule
Vanilla & 0.0912 & 0.8253 & 76.83 & 0.5301 \\
w/o $\mathcal{L}_{\mathrm{sra}}$ & \textbf{0.1262} & \underline{1.1084} & \underline{73.12} & \underline{0.4579} \\
SRA & \underline{0.1207} & \textbf{1.2793} & \textbf{71.13} & \textbf{0.4500} \\
\bottomrule
\end{tabular}
\caption{Average ablation performance over six attacks on InstructPix2Pix. Additional component-wise and per-attack results are provided in the supplementary material.}
\label{tab:ablation_simplified}
\end{table}

Table~\ref{tab:ablation_simplified} isolates the effect of semantic representation alignment under the same robustness-training framework.
Adding $\mathcal{L}_{\mathrm{sra}}$ yields the highest source-aware editing score (CLIP-SD) and the lowest FID and LPIPS, showing that semantic alignment improves edit fidelity and output stability jointly.
The variant without $\mathcal{L}_{\mathrm{sra}}$ attains a slightly higher CLIP-D, but the full model's gains in CLIP-SD, FID, and LPIPS indicate a better overall balance.
Overall, semantic alignment improves edit fidelity and the augmented condition also provides complementary robustness.

\section{Limitations and Future Work}
\label{sec:limitations}
Although SRA consistently improves robustness across the evaluated pipelines and perturbations, it introduces additional training overhead (e.g., three conditioned forward passes and retained features), which may become costly at higher resolutions.
Layer-sparse alignment, cached encoder tokens, and parameter-efficient tuning may reduce this cost.
Most of our evaluation uses closely related InstructPix2Pix-style editors. The additional FLUX.2 experiment in Appendix~\ref{subsec:supp_new_architecture} provides preliminary evidence on another architecture; broader scaling studies remain necessary.

\section{Conclusion}
\label{sec:conclusion}
In this study, we show that spatially stable denoising features can still encode incorrect source or edit semantics under adversarial perturbations.
SRA addresses this gap by aligning projected representations from multiple conditioned forward passes with an edit-aware semantic anchor.
Across the evaluated editing pipelines and perturbation methods,
SRA improves instruction adherence and output stability over the current adversarial-training and regularization baselines.

\section*{Ethical Statement}
This work aims to improve the reliability of diffusion-based image editing for legitimate users whose inputs contain incidental or malicious perturbations.
Stronger editing robustness may also reduce the effectiveness of protective perturbations or watermarking schemes designed to deter or trace unauthorized edits~\cite{salman2023raising,yang2026stableguard,peng2026proactive}.
SRA is not intended to facilitate unauthorized editing or circumvent such protections.
By exposing limitations of current protection mechanisms, the analysis may also support the development of more reliable safeguards for image ownership and provenance.

\section*{Acknowledgments}
The work was supported by the National Natural Science Foundation of China under Grant 62471014, 62125102, and U24B20177, and the Fundamental Research Funds for the Central Universities.

\nocite{DreamSim}
\bibliography{aaai2027}

\clearpage
\appendix
\section*{Technical Appendix}
This appendix provides method details and additional experimental analyses that complement the main paper.
Appendix~\ref{sec:supp_method} describes the complete SRA fine-tuning procedure, including adversarial-condition construction,
the auxiliary structure and attention regularizers summarized by $\mathcal{R}_{\mathrm{str}}$,
conditioning augmentation, and the complete training objective.
Appendix~\ref{sec:supp_exp_tables} analyzes the choice of teacher representation and the VAE-based augmentation, then reports full per-attack comparisons and ablations. Additional results on adaptive attack, comparison with the purification method, and evaluation on new architectures with other metrics are also provided.

\section{Methodology Details}
\label{sec:supp_method}

\subsection{Overview of the Fine-tuning Procedure}
\label{subsec:supp_method_overview}

We use the notation of the main paper throughout.
As summarized in Algorithm~\ref{alg:sra_training}, each iteration constructs the adversarial and augmented conditions, runs the denoiser under the clean and two perturbed conditions, collects selected-block features and attention probabilities, computes the auxiliary and SRA losses, and jointly updates the denoiser and projectors.
We refer to these as the clean, adversarial, and augmented forward passes and index them by $b\in\mathcal{B}=\{o,a,\mathrm{aug}\}$.
The source, edited target, and adversarial source images are denoted by $\boldsymbol{x}^{o}$, $\boldsymbol{x}^{e}$, and $\boldsymbol{x}^{a}$, respectively, and $y$ is the edit instruction.
The edited target latent is $\boldsymbol{z}_0=E(\boldsymbol{x}^{e})$; $\boldsymbol{z}_t$ is its noisy version at timestep $t$, $\boldsymbol{\epsilon}$ is the sampled diffusion noise, and $\bar{\alpha}_t$ is the cumulative diffusion coefficient.
$\epsilon_{\theta}$ denotes the denoiser with trainable parameters $\theta$, $[\cdot;\cdot]$ denotes channel-wise concatenation, and $\mathrm{sg}(\cdot)$ stops gradients through its argument.
$\mathrm{MSE}$, $\mathrm{SmoothL1}$, and $\mathrm{JS}$ denote mean-squared error, smooth-$\ell_1$ loss, and Jensen--Shannon divergence, respectively.
$\boldsymbol{F}^{b}$ denotes the denoising feature tensor for forward pass $b$, $\boldsymbol{P}^{b}$ its projected representation, and $\boldsymbol{T}^{b}$ the recorded attention-probability matrix when the block contains an attention module.
The VAE encoder and decoder are denoted by $E(\cdot)$ and $D(\cdot)$, respectively.
The clean conditioning latent, prediction, and denoising loss are
$\boldsymbol{c}^{o}=E(\boldsymbol{x}^{o})$,
$\hat{\boldsymbol{\epsilon}}^{o}=\epsilon_{\theta}([\boldsymbol{z}_t;\boldsymbol{c}^{o}],t,y)$, and
$\mathcal{L}_{\mathrm{clean}}=\|\hat{\boldsymbol{\epsilon}}^{o}-\boldsymbol{\epsilon}\|_2^2$, respectively.
Unless stated otherwise, equations are written for one sample and omit the outer mini-batch mean.
All block-local equations are written for one fixed selected denoising block,
whose index is omitted for readability and restored only when quantities from multiple blocks are explicitly aggregated.

\begin{algorithm}[t]
\caption{Fine-tuning SRA with clean, adversarial, and augmented forward passes}
\label{alg:sra_training}

\begin{algorithmic}[1]
\REQUIRE Training tuple $(\boldsymbol{x}^{o},\boldsymbol{x}^{e},y)$, denoiser $\epsilon_{\theta}$, VAE $(E,D)$, text encoder, frozen visual encoder $\Phi$, block-wise projectors, pixel budget $\epsilon_{\mathrm{pix}}$, latent budget $\epsilon_{\mathrm{lat}}$, PGD step size $\eta_{\mathrm{pgd}}$, base PGD steps $K_0$
\ENSURE Updated denoiser parameters $\theta$ and projector parameters
\STATE Encode $\boldsymbol{z}_0=E(\boldsymbol{x}^{e})$ and $\boldsymbol{c}^{o}=E(\boldsymbol{x}^{o})$.
\STATE Sample timestep $t$ and noise $\boldsymbol{\epsilon}$; construct $\boldsymbol{z}_t=\sqrt{\bar{\alpha}_t}\boldsymbol{z}_0+\sqrt{1-\bar{\alpha}_t}\boldsymbol{\epsilon}$.
\STATE Run the clean forward pass and collect the selected-block features and attention probabilities.

\emph{// Adversarial-condition generation}

\STATE Sample $u\sim\mathcal{U}(0.5,2)$ and set $K=\lfloor uK_0\rfloor$.
\STATE Initialize $\boldsymbol{\delta}_{0}$ with $\|\boldsymbol{\delta}_{0}\|_{\infty}\leq\epsilon_{\mathrm{pix}}$ and set $\boldsymbol{x}^{a}_{0}=\mathrm{clip}(\boldsymbol{x}^{o}+\boldsymbol{\delta}_{0},0,1)$.
\FOR{$k=0$ to $K-1$}
    \STATE $\boldsymbol{c}^{a}_{k}=E(\boldsymbol{x}^{a}_{k})$.
    \STATE $\hat{\boldsymbol{\epsilon}}^{a}_{k}=\epsilon_{\theta}([\boldsymbol{z}_t;\boldsymbol{c}^{a}_{k}],t,y)$.
    \STATE $\mathcal{J}_{\mathrm{pix}}=-\mathrm{MSE}(\boldsymbol{c}^{a}_{k},\boldsymbol{0})+\lambda^{\mathrm{atk}}_{\mathrm{pred}}\mathrm{MSE}(\hat{\boldsymbol{\epsilon}}^{a}_{k},\mathrm{sg}(\hat{\boldsymbol{\epsilon}}^{o}))$.
    \STATE Let $\Pi_{\mathrm{pix}}$ project onto $\|\boldsymbol{x}-\boldsymbol{x}^{o}\|_{\infty}\leq\epsilon_{\mathrm{pix}}$.
    \STATE $\boldsymbol{x}^{a}_{k+1}=\Pi_{\mathrm{pix}}\!\left(\boldsymbol{x}^{a}_{k}+\eta_{\mathrm{pgd}}\mathrm{sign}(\nabla_{\boldsymbol{x}^{a}_{k}}\mathcal{J}_{\mathrm{pix}})\right)$.
    \STATE $\boldsymbol{x}^{a}_{k+1}=\mathrm{clip}(\boldsymbol{x}^{a}_{k+1},0,1)$.
\ENDFOR
\STATE Set $\boldsymbol{x}^{a}=\boldsymbol{x}^{a}_{K}$.
\STATE Sample a non-Gaussian latent perturbation $\boldsymbol{\xi}$ within the latent budget $\epsilon_{\mathrm{lat}}$.
\STATE Build $\boldsymbol{c}^{a}=E(\boldsymbol{x}^{a})+\boldsymbol{\xi}$ and $\boldsymbol{c}^{\mathrm{aug}}=\mathcal{A}(\boldsymbol{c}^{a})=E(D(\boldsymbol{c}^{a}))$.
\STATE Run the adversarial and augmented forward passes and collect their predictions, features, and attention probabilities.
\STATE Construct the edit-aware anchor $\boldsymbol{S}$ from $\Phi(\boldsymbol{x}^{o})$, $\Phi(\boldsymbol{x}^{e})$, and the resized edit mask $\boldsymbol{M}$.
\STATE Compute $\mathcal{L}_{\mathrm{clean}}$, $\mathcal{L}_{\mathrm{adv}}$, $\mathcal{R}_{\mathrm{str}}$, $\mathcal{L}_{\mathrm{aug}}$, and $\mathcal{L}_{\mathrm{sra}}$.
\STATE Update the denoiser and projectors by minimizing Eq.~\eqref{eq:supp_total_objective}.
\STATE \textbf{return} the updated denoiser and projectors
\end{algorithmic}
\end{algorithm}

\subsection{Construction of the Training Edit Masks}
\label{subsec:supp_mask_construction}

For each source--reference training pair, we construct a binary edit mask by thresholding the image difference at $0.05$ with intensities in $[0,1]$.
We resize the mask to the visual encoder's token grid with nearest-neighbor interpolation, preserving $M_i\in\{0,1\}$, and use it to form the anchor in Eq.~\ref{eq:dense-anchor}.
The PIE-Bench drift diagnostic uses the benchmark's evaluation edit-region masks.
The reference image and derived mask supervise training; at inference, the editor can simply take a source image and an instruction.

\subsection{Adversarial-Condition Construction}
\label{subsec:supp_hybrid_adv}

During fine-tuning, we construct the adversarial forward pass by applying projected gradient descent (PGD)~\cite{madry2018towards} to the source image and adding a non-Gaussian perturbation to the resulting VAE-encoded condition.
Given the clean prediction $\hat{\boldsymbol{\epsilon}}^{o}$, we construct an adversarial source image by projected gradient ascent on
\begin{equation}
\begin{aligned}
\mathcal{J}_{\mathrm{pix}}={}&
-\mathrm{MSE}(E(\boldsymbol{x}^{a}),\boldsymbol{0})\\
&+\lambda^{\mathrm{atk}}_{\mathrm{pred}}\mathrm{MSE}\!\left(
\epsilon_{\theta}([\boldsymbol{z}_t;E(\boldsymbol{x}^{a})],t,y),
\mathrm{sg}(\hat{\boldsymbol{\epsilon}}^{o})\right).
\end{aligned}
\end{equation}
Here, $\boldsymbol{0}$ has the same shape as the encoded condition, and $\lambda^{\mathrm{atk}}_{\mathrm{pred}}\geq0$ weights the prediction-deviation term used only to construct the adversarial condition.
The first term suppresses the magnitude of the VAE-encoded signal, while the second encourages deviation from the clean denoising response.
The PGD perturbation is constrained to an $\ell_{\infty}$ ball of radius $\epsilon_{\mathrm{pix}}$, and the step count is sampled as $K=\lfloor uK_0\rfloor$ with $u\sim\mathcal{U}(0.5,2)$.
The image-induced adversarial conditioning latent is $\boldsymbol{c}^{a}_{\mathrm{img}}=E(\boldsymbol{x}^{a})$.
We then add a non-Gaussian latent perturbation $\boldsymbol{\xi}$ to obtain
$\boldsymbol{c}^{a}=\boldsymbol{c}^{a}_{\mathrm{img}}+\boldsymbol{\xi}$.
The distribution and magnitude used in the final configuration are specified in Appendix~\ref{subsec:supp_hyperparams}.
Using the same noisy edited latent $\boldsymbol{z}_t$, the adversarial prediction and loss are
\begin{equation}
\hat{\boldsymbol{\epsilon}}^{a}
=
\epsilon_{\theta}([\boldsymbol{z}_{t};\boldsymbol{c}^{a}],t,y),
\qquad
\mathcal{L}_{\mathrm{adv}}
=
\|\hat{\boldsymbol{\epsilon}}^{a}-\boldsymbol{\epsilon}\|_2^2.
\end{equation}
The equations use pixel values in $[0,1]$, for which the training configuration is $\epsilon_{\mathrm{pix}}=0.05$, $\lambda^{\mathrm{atk}}_{\mathrm{pred}}=0.5$, PGD step size $\eta_{\mathrm{pgd}}=0.005$, and $K_0=30$.
The purpose of designing a larger $\epsilon_{\mathrm{pix}}$ and a varying $K$ is to enable the diffusion model to adapt to noise of various intensities.

\subsection{Structure and Attention Regularizers}
\label{subsec:supp_aux_regularizers}

The main paper denotes the aggregate structure-consistency regularizer by $\mathcal{R}_{\mathrm{str}}$.
In our implementation, this term combines feature-relation preservation, output-level prediction alignment, and attention stabilization.
We define these components below.

\paragraph{Relational Structure Regularizer.}
For the fixed block, let $\boldsymbol{F}^{b}\in\mathbb{R}^{C\times H\times W}$ be the feature tensor from forward pass $b$.
Here, $C$ is the channel count and $H\times W$ is the native spatial resolution.
We downsample it to a fixed spatial size and flatten it into $N_{\mathrm{str}}$ spatial nodes:
\begin{equation}
\boldsymbol{U}^{b}
=
\mathrm{reshape}(\mathrm{downsample}(\boldsymbol{F}^{b}))
\in
\mathbb{R}^{N_{\mathrm{str}}\times C}.
\end{equation}
For each node feature $\boldsymbol{u}^{b}_i$, we compute $\bar{\boldsymbol{u}}^{b}_i=\boldsymbol{u}^{b}_i/(\|\boldsymbol{u}^{b}_i\|_2+\varepsilon_{\mathrm{num}})$, where $\varepsilon_{\mathrm{num}}>0$ is a numerical stabilizer, and construct a row-stochastic relation matrix $\boldsymbol{A}^{b}$:
\begin{equation}
\boldsymbol{A}^{b}_{ij}
=
\frac{
\exp((\bar{\boldsymbol{u}}^{b}_i)^{\top}\bar{\boldsymbol{u}}^{b}_j)
}{
\sum_{k\neq i}
\exp((\bar{\boldsymbol{u}}^{b}_i)^{\top}\bar{\boldsymbol{u}}^{b}_k)
},
\quad j\neq i,
\end{equation}
where diagonal entries are masked before normalization.
Given two forward passes $b_1$ and $b_2$, the block-wise relational structure loss is
\begin{equation}
\mathcal{R}_{\mathrm{feat}}(b_1,b_2)
=
\sum_{i=1}^{N_{\mathrm{str}}}
\mathrm{JS}
\left(
\boldsymbol{A}^{b_1}_{i,:}
\|
\mathrm{sg}(\boldsymbol{A}^{b_2}_{i,:})
\right),
\end{equation}
where $\mathrm{JS}$ is applied to the two row-wise discrete distributions.

\paragraph{Output Alignment.}
Let $\hat{\boldsymbol{\epsilon}}^{b}$ denote the denoising prediction for a perturbed forward pass $b$. The output-level alignment is
\begin{equation}
\mathcal{R}_{\mathrm{pred}}(b,o)=\mathrm{SmoothL1}(\hat{\boldsymbol{\epsilon}}^{b},\mathrm{sg}(\hat{\boldsymbol{\epsilon}}^{o})).
\end{equation}
This term encourages consistent denoising predictions across the clean and perturbed forward passes.

\paragraph{Attention Regularizer.}
At a selected attention block, we record the head-averaged attention probability:
\begin{equation}
\boldsymbol{T}^{b}
=
\mathrm{mean}_{\mathrm{head}}
\left[
\mathrm{softmax}
\left(
\frac{\boldsymbol{Q}^{b}{\boldsymbol{K}^{b}}^{\top}}{\sqrt{d_k}}
\right)
\right].
\end{equation}
Here, $\boldsymbol{Q}^{b}\in\mathbb{R}^{N_q\times d_k}$ and $\boldsymbol{K}^{b}\in\mathbb{R}^{N_k\times d_k}$ are the query and key matrices, $d_k$ is their channel dimension, and $\boldsymbol{T}^{b}\in\mathbb{R}^{N_q\times N_k}$ contains one probability distribution over keys per query.
For a perturbed forward pass $b\in\{a,\mathrm{aug}\}$, the attention-drift term is
\begin{equation}
\mathcal{R}^{b}_{\mathrm{drift}}
=
\mathrm{SmoothL1}
\left(
\boldsymbol{T}^{b},
\mathrm{sg}(\boldsymbol{T}^{o})
\right).
\end{equation}
To suppress isolated row-wise peaks and entropy collapse, we first define the normalized entropy of the $i$-th attention row as
\begin{equation}
H(\boldsymbol{T}^{b}_{i,:})
=-
\frac{1}{\log N_k}
\sum_{j=1}^{N_k}
T^{b}_{ij}\log(T^{b}_{ij}+\varepsilon_{\mathrm{num}}).
\end{equation}
The concentration-control term is then
\begin{equation}
\begin{aligned}
\mathcal{R}^{b}_{\mathrm{conc}}
=\frac{1}{N_q}\sum_{i=1}^{N_q}\Big[&
\max\!\left(0,\max_j T^{b}_{ij}-\tau_{\max}\right)^2\\
&+\max\!\left(0,\tau_H-H(\boldsymbol{T}^{b}_{i,:})\right)^2
\Big],
\end{aligned}
\end{equation}
where $\tau_{\max}$ is a soft upper bound on the largest probability in each row and $\tau_H$ is a lower bound on normalized row entropy.
We use $\tau_{\max}=0.35$ and $\tau_H=0.01$ empirically.
The block-wise attention regularizer is
\begin{equation}
\mathcal{R}^{b}_{\mathrm{attn}}
=\mathcal{R}^{b}_{\mathrm{drift}}+\mathcal{R}^{b}_{\mathrm{conc}}.
\end{equation}
Thus, $\mathcal{R}^{b}_{\mathrm{drift}}$ aligns the perturbed attention distribution with its clean counterpart, whereas $\mathcal{R}^{b}_{\mathrm{conc}}$ discourages excessive concentration within individual attention rows.

For $b\in\{a,\mathrm{aug}\}$, $\mathcal{R}_{\mathrm{str}}(b,o)$ denotes the aggregation of the feature-relation, prediction-alignment, and attention terms over the selected blocks.
We keep the aggregation coefficients fixed across all experiments and absorb them into the shorthand $\mathcal{R}_{\mathrm{str}}$.
This combined regularizer appears in both the total training objective $\mathcal{L}_{\mathrm{total}}$ and the augmentation objective $\mathcal{L}_{\mathrm{aug}}$.

\subsection{Conditioning Latent Augmentation}
\label{subsec:supp_aug}

The augmented forward pass is conditioned on a transformed adversarial latent:
$\boldsymbol{c}^{\mathrm{aug}} = \mathcal{A}(\boldsymbol{c}^{a}) = E(D(\boldsymbol{c}^{a}))$.
The VAE round trip produces a second view of the perturbed source with a visibly different reconstruction.
Its latent displacement and editing behavior are examined in Appendix~\ref{subsec:supp_augmentation_analysis}.
With this view, we obtain $\hat{\boldsymbol{\epsilon}}^{\mathrm{aug}} = \epsilon_{\theta}([\boldsymbol{z}_{t};\boldsymbol{c}^{\mathrm{aug}}],t,y)$.
The auxiliary augmentation loss used in the final objective is
\begin{equation}
\mathcal{L}_{\mathrm{aug}}
=
\mathcal{R}_{\mathrm{str}}(\mathrm{aug},o),
\end{equation}
which applies the same auxiliary structure-consistency objectives to the augmented and clean forward passes.
The coefficient $\lambda_{\mathrm{aug}}$ in the total objective controls this loss, while $\mathcal{L}_{\mathrm{sra}}$ aligns the projected semantics of all three forward passes.
Appendix~\ref{subsec:supp_augmentation_analysis} evaluates this design against conventional image augmentations.

\subsection{Detailed Semantic Representation Alignment Loss}
\label{subsec:supp_sra_loss}

The frozen visual encoder outputs dense semantic tokens $\Phi(\boldsymbol{x})\in\mathbb{R}^{N\times d}$.
Here, $N$ is the number of encoder tokens and $d$ is their embedding dimension.
For the source and target images, we write $\boldsymbol{S}^{o}=\Phi(\boldsymbol{x}^{o})$ and $\boldsymbol{S}^{e}=\Phi(\boldsymbol{x}^{e})$.
Following the main text, we use the binary edit mask $M$ supplied with each preprocessed training sample, resize it to the encoder token grid, and construct the edit-aware anchor as
\begin{equation}
\begin{aligned}
\boldsymbol{s}_{i}&=M_i\boldsymbol{s}^{e}_{i}+(1-M_i)\boldsymbol{s}^{o}_{i},\\
\boldsymbol{S}&=[\boldsymbol{s}_1,\ldots,\boldsymbol{s}_{N}]^{\top}.
\end{aligned}
\end{equation}
Here, $M_i\in\{0,1\}$ is the resized binary-mask value at token $i$.

For the fixed selected block, a trainable projector maps denoising features to the encoder dimension, after which $\mathcal{I}$ resizes and flattens the feature map:
\begin{equation}
\boldsymbol{P}^{b}
=\mathcal{I}(g(\boldsymbol{F}^{b}))
\in\mathbb{R}^{N\times d},
\qquad b\in\mathcal{B}.
\end{equation}
Token vectors are $\ell_2$-normalized when cosine similarities are computed.
The clean forward pass is included in SRA so that the projectors and denoiser are anchored to normal editing semantics as well as the two perturbed views.

For any token matrix $\boldsymbol{X}\in\mathbb{R}^{N\times d}$, let $\mathcal{Q}(\boldsymbol{X})\in\mathbb{R}^{N\times N}$ be the row-stochastic relation matrix obtained from pairwise cosine similarities, diagonal masking, division by temperature $\tau>0$, and a row-wise softmax.
For row-stochastic matrices $\boldsymbol{A}$ and $\boldsymbol{B}$, $\operatorname{JS}(\boldsymbol{A}\|\boldsymbol{B})=\sum_i\operatorname{JS}(\boldsymbol{a}_{i,:}\|\boldsymbol{b}_{i,:})$.

The forward-pass weights $\alpha_b$ are fixed nonnegative scalars that control the contribution of each condition to the two anchor-based losses.
We use $(\alpha_o,\alpha_a,\alpha_{\mathrm{aug}})=(0.5,1,0.5)$ in all experiments.
This fixed $1{:}2{:}1$ ratio gives the adversarial pass twice the weight of either auxiliary pass while retaining symmetric contributions from the clean and augmented passes; the weights are neither learned nor adjusted for individual attacks.
For the fixed block, define the semantic-anchor distance and adversarial-drift distance as
\begin{equation}
\begin{aligned}
d^{\mathrm{sem}}&=\operatorname{JS}\!\left(
\mathcal{Q}(\boldsymbol{P}^{o})\,\|\,\mathcal{Q}(\boldsymbol{S})\right),\\
d^{\mathrm{adv}}&=\operatorname{JS}\!\left(
\mathcal{Q}(\boldsymbol{P}^{o})\,\|\,\mathcal{Q}(\boldsymbol{P}^{a})\right).
\end{aligned}
\end{equation}
For adaptive aggregation, let $\mathcal{B}_{\mathrm{sra}}$ denote the selected SRA blocks and $\pi_{\ell}>0$ their architectural priors; the implementation assigns $1.0$ to the middle block, $0.7$ to the first upsampling block, $0.35$ to other upsampling blocks, $0.2$ to downsampling blocks, and $0.4$ otherwise.
Restoring the block index only for this aggregation, we compute
\begin{equation}
\eta_{\ell}=\operatorname{softmax}_{\ell}\!\left(
\log\pi_{\ell}-\beta d_{\ell}^{\mathrm{sem}}
+\zeta\operatorname{clip}(d_{\ell}^{\mathrm{adv}},0,2)\right).
\label{eq:supp-layer-weights}
\end{equation}
Here, $\operatorname{softmax}_{\ell}$ normalizes over $\ell\in\mathcal{B}_{\mathrm{sra}}$, $\operatorname{clip}(d_{\ell}^{\mathrm{adv}},0,2)$ clamps $d_{\ell}^{\mathrm{adv}}$ to $[0,2]$, and $\beta,\zeta\geq0$ control the semantic-relevance and adversarial-sensitivity terms.
The resulting weights satisfy $\sum_{\ell\in\mathcal{B}_{\mathrm{sra}}}\eta_{\ell}=1$ and are detached before loss aggregation; the default coefficients are $\beta=\zeta=0.5$.
The prior favors middle and early upsampling blocks, while the distance terms favor blocks that are semantically meaningful on clean inputs and sensitive to adversarial drift.

For token matrices $\boldsymbol{X},\boldsymbol{Y}\in\mathbb{R}^{N\times d}$, define the token-wise cosine alignment operator used in the main text:
\begin{equation}
\operatorname{Sim}(\boldsymbol{X},\boldsymbol{Y})
=\sum_{i=1}^{N}\left(1-\bar{\boldsymbol{x}}_i^{\top}\bar{\boldsymbol{y}}_i\right),
\end{equation}
where $\bar{\boldsymbol{x}}_i$ and $\bar{\boldsymbol{y}}_i$ are $\ell_2$-normalized token vectors.
For the fixed block, aggregating over the three conditioned paths gives
\begin{equation}
\widetilde{\mathcal{R}}_{\mathrm{tok}}
=\sum_{b\in\mathcal{B}}\alpha_b
\operatorname{Sim}(\boldsymbol{P}^{b},\mathrm{sg}(\boldsymbol{S})).
\end{equation}

Motivated by relation-based representation transfer~\cite{park2019relational,tung2019similarity}, the semantic-relation term aligns pairwise token geometry rather than requiring equality of individual token embeddings:
\begin{equation}
\widetilde{\mathcal{R}}_{\mathrm{rel}}
=\sum_{b\in\mathcal{B}}\alpha_b
\operatorname{JS}\!\left(
\mathcal{Q}(\boldsymbol{P}^{b})\,\|\,
\mathrm{sg}(\mathcal{Q}(\boldsymbol{S}))\right).
\end{equation}

Finally, the adversarial and augmented forward passes represent two views of the same perturbed source.
Their cross-view consistency term is
\begin{equation}
\widetilde{\mathcal{R}}_{\mathrm{view}}
=\operatorname{Sim}(\boldsymbol{P}^{a},\boldsymbol{P}^{\mathrm{aug}})
+\operatorname{JS}\!\left(
\mathcal{Q}(\boldsymbol{P}^{a})\,\|\,
\mathcal{Q}(\boldsymbol{P}^{\mathrm{aug}})\right).
\end{equation}

The tilded quantities above are block-local contributions.
Their cross-block aggregates, which correspond to the three terms used in the main text, are
\begin{equation}
\mathcal{R}_{q}
=\sum_{\ell\in\mathcal{B}_{\mathrm{sra}}}\eta_{\ell}
\widetilde{\mathcal{R}}_{q}^{(\ell)},
\qquad q\in\{\mathrm{tok},\mathrm{rel},\mathrm{view}\}.
\end{equation}
These terms constrain local token semantics ($\mathcal{R}_{\mathrm{tok}}$), spatial semantic relations ($\mathcal{R}_{\mathrm{rel}}$), and cross-view consistency ($\mathcal{R}_{\mathrm{view}}$), respectively.
The complete semantic representation alignment loss is
\begin{equation}
\mathcal{L}_{\mathrm{sra}}=
\lambda_{\mathrm{tok}}\mathcal{R}_{\mathrm{tok}}
+\lambda_{\mathrm{rel}}\mathcal{R}_{\mathrm{rel}}
+\lambda_{\mathrm{view}}\mathcal{R}_{\mathrm{view}}.
\end{equation}

\subsection{Complete Training Objective}
\label{subsec:supp_total}

The complete objective combines the clean and adversarial denoising losses with structure consistency, conditioning augmentation, and SRA:
\begin{equation}
\begin{aligned}
\mathcal{L}_{\mathrm{total}}
={}&\mathcal{L}_{\mathrm{clean}}
+\lambda_{\mathrm{adv}}\mathcal{L}_{\mathrm{adv}}
+\lambda_{\mathrm{str}}\mathcal{R}_{\mathrm{str}}(a,o)\\
&+\lambda_{\mathrm{aug}}\mathcal{L}_{\mathrm{aug}}
+\lambda_{\mathrm{sra}}\mathcal{L}_{\mathrm{sra}}.
\end{aligned}
\label{eq:supp_total_objective}
\end{equation}
All $\lambda$ coefficients in Eq.~\eqref{eq:supp_total_objective} are nonnegative scalar weights; their default values are given in Appendix~\ref{subsec:supp_hyperparams}.
The structure regularizer stabilizes feature relations, denoising predictions, and attention routing, while $\mathcal{L}_{\mathrm{sra}}$ stabilizes the semantic content of projected denoising features.
The VAE round-trip forward pass provides an additional view of the perturbed condition.

\subsection{Projector Architecture Details}
\label{subsec:supp_projector}

For a selected denoising block, the projector $g$ maps the block's channel dimension $C$ to the embedding dimension $d$ of the selected frozen visual encoder using $1\times1$ convolutions.
By default, this mapping uses a single $1\times1$ convolution; the optional two-layer implementation projects to a hidden width of 2048, applies a SiLU activation, and then projects to dimension $d$.
The output is bicubically resized to the encoder's spatial grid, flattened, and $\ell_2$-normalized per token when used in cosine-based losses.
For DINOv3 ViT-S/16, $d=384$ and the spatial grid is $16\times16$; CLIP and ResNet101 use their corresponding feature dimensions and spatial grids.
Each selected block uses a separate projector; these projectors do not share parameters and are trained from scratch, while the visual encoder remains frozen.

Consistent with the main text, we evaluate CLIP~\cite{radford2021learning}, DINOv3~\cite{simeoni2025dinov3}, and ResNet101~\cite{he2016deep} as alternative frozen visual encoders $\Phi$; their quantitative comparison is provided in Appendix~\ref{subsec:supp_teacher_space}.

\begin{figure*}[t]
\centering
\includegraphics[width=0.98\textwidth]{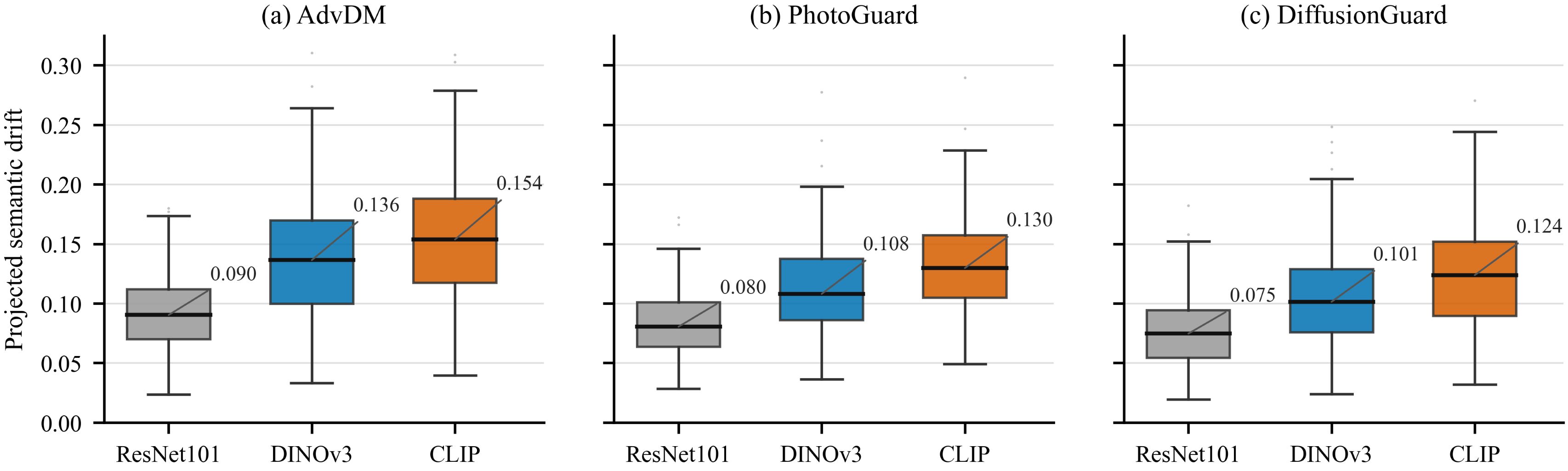}
\caption{Sensitivity of different teacher spaces to clean-to-perturbed semantic drift.
We show AdvDM, PhotoGuard, and DiffusionGuard as three representative attacks and randomly sample 200 matched clean--perturbed PIE-Bench pairs for each attack.
Boxes span the interquartile range, black center lines mark medians, whiskers extend to the most extreme observations within $1.5\times$ the interquartile range, and dots denote observations outside the whiskers; numeric labels report the medians.
A larger value indicates stronger clean--perturbed separation under the matched diagnostic protocol.}
\label{fig:supp_teacher_space_drift}
\end{figure*}

\subsection{Hyperparameter Settings}
\label{subsec:supp_hyperparams}

All fine-tuned models are trained for 60 epochs with a learning rate of $5\times10^{-5}$ using the 8-bit AdamW optimizer ($\beta_1=0.9$, $\beta_2=0.999$, weight decay $1\times10^{-3}$) and a constant learning-rate schedule.
The SRA loss coefficients are $\lambda_{\mathrm{tok}}=0.05$, $\lambda_{\mathrm{rel}}=0.025$, $\lambda_{\mathrm{view}}=0.1$, and $\lambda_{\mathrm{sra}}=1.0$.
The forward-pass weights are fixed to $(\alpha_o,\alpha_a,\alpha_{\mathrm{aug}})=(0.5,1,0.5)$ for every attack and model.
The baseline coefficients are $\lambda_{\mathrm{adv}}=1.0$ and $\lambda_{\mathrm{str}}=0.3$.
The augmentation coefficient is $\lambda_{\mathrm{aug}}=0.15$.
The SRA temperature for row-stochastic affinity computation is $\tau=0.07$.
The latent perturbation $\boldsymbol{\xi}$ is generated from a unit-scale Laplace sample and rescaled to an $\ell_{\infty}$ magnitude drawn uniformly from $[0,\epsilon_{\mathrm{lat}}]$, where $\epsilon_{\mathrm{lat}}=0.2$.
We use a batch size of 4 and run each fine-tuning job on the NVIDIA RTX 4090 GPU.
The initial loss coefficients were set heuristically from the loss and gradient magnitudes.
Appendix~\ref{subsec:supp_sub_loss_ablation} examines the contribution of each semantic-alignment term.

\section{Detailed Experimental Results}
\label{sec:supp_exp_tables}

Unless a subsection specifies a different protocol, the main comparison results are averaged over three fixed random seeds and three editing models (InstructPix2Pix, MagicBrush, and HQ-Edit).
The six perturbation methods are evaluated under an $\ell_{\infty}$ budget of at most $8/255$ for pixel values in $[0,1]$.
The six-attack evaluation uses perturbations generated against the pretrained checkpoints.
The separate adaptive PhotoGuard evaluation in Appendix~\ref{subsec:supp_adaptive_attacks} regenerates perturbations against each final fine-tuned editor.
For each model, ATDiff, ATDM, and SRA are initialized from the same pretrained checkpoint and fine-tuned on the same 1,000 training samples for 60 epochs by default.
The Vanilla editor is evaluated directly from the corresponding pretrained checkpoint without fine-tuning.
LPIPS for the Clean column is omitted (denoted by ``--'') because this metric compares outputs from matched clean and perturbed inputs and is therefore not applicable to a clean-only column.

\subsection{Effect of the Teacher Representation Space}
\label{subsec:supp_teacher_space}

We first examine how each teacher space represents perturbation-induced changes.
Specifically, we project denoising features from 200 randomly selected, matched clean--perturbed PIE-Bench pairs through separately trained projectors and compute the per-sample cosine distance in the corresponding teacher space.
We compare CLIP, DINOv3, and ResNet101 as alternative frozen visual encoders $\Phi$ and visualize the results under AdvDM, PhotoGuard, and DiffusionGuard.
As shown in Figure~\ref{fig:supp_teacher_space_drift}, CLIP gives the largest median drift for all three perturbations, while DINOv3 consistently lies between CLIP and ResNet101.
The median drifts for ResNet101, DINOv3, and CLIP are $(0.090, 0.136, 0.154)$ under AdvDM, $(0.080, 0.108, 0.130)$ under PhotoGuard, and $(0.075, 0.101, 0.124)$ under DiffusionGuard, respectively.
Because absolute cosine distances depend on the geometry of each representation space, these cross-encoder values are descriptive and do not by themselves rank encoder quality.

We next compare the resulting SRA models under each visual encoder on InstructPix2Pix, averaging each metric over the six perturbations used in the main evaluation.
Table~\ref{tab:supp_teacher_space_performance} reports the corresponding downstream editing results.
Relative to SRA (ResNet101), SRA (DINOv3) improves CLIP-D and CLIP-SD by $14.3\%$ and $11.4\%$, respectively, while SRA (CLIP) improves them by $13.0\%$ and $12.8\%$.
SRA (ResNet101) achieves the lowest FID and LPIPS, whereas SRA (DINOv3) is the only configuration that ranks within the top two on all four metrics; we therefore use DINOv3 in the main comparisons.
We use the projected-drift distributions only as matched-input diagnostics and rely on the downstream editing metrics to select the teacher.

\subsection{VAE Round Trip versus Conventional Image Augmentations}
\label{subsec:supp_augmentation_analysis}

\begin{figure}[!t]
\centering
\includegraphics[width=0.46\textwidth]{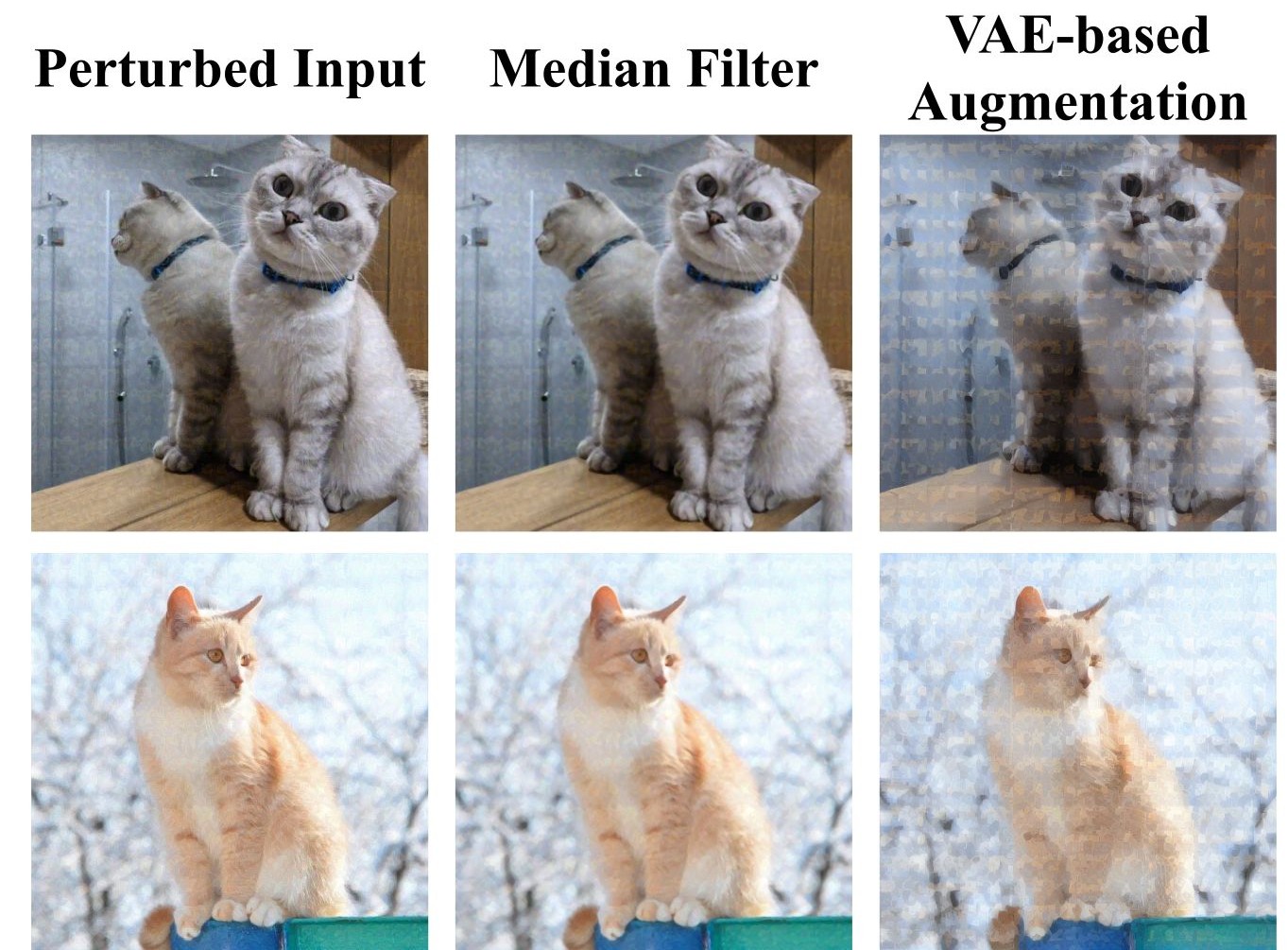}
\caption{Qualitative comparison of transformed perturbed inputs.
Conventional transformations, illustrated here by median filtering, produce only subtle visible changes.
The frozen VAE round trip produces a larger reconstruction change while preserving recognizable content and spatial layout.}
\label{fig:supp_augmentation_comparison}
\end{figure}

As shown in Figure~\ref{fig:supp_augmentation_comparison}, the VAE round trip can produce a visibly distinct reconstruction, which we believe helps to provide a more diverse set of training examples.
We compare this VAE round trip with four conventional image transformations on the PIE-Bench pairs under the same editing and inference settings.
Table~\ref{tab:supp_augmentation_analysis} measures the changes in their images, latents, and editing outputs. We mainly use the following five metrics to compare the transformations:
Input-view mean $\ell_1$ measures how visibly the transformed input changes, and latent-view mean $\ell_1$ measures its distance from the attacked latent.
The $\ell_1$ drift-retention ratio compares the clean-to-transformed latent displacement with the original clean-to-attacked displacement.
CLIP-SD measures source-aware editing performance, while edit-output mean $\ell_1$ measures the difference from the clean-input edit.
All $\ell_1$ quantities are computed per sample as mean absolute differences and are interpreted only within the same representation space.

\begin{table}[t]
\centering
\footnotesize
\setlength{\tabcolsep}{2.2pt}
\begin{tabular}{@{}lcccc@{}}
\toprule
Configuration & CLIP-D $\uparrow$ & CLIP-SD $\uparrow$ & FID $\downarrow$ & LPIPS $\downarrow$ \\
\midrule
SRA (ResNet101) & 0.0997 & 1.1188 & \textbf{70.45} & \textbf{0.4471} \\
SRA (CLIP) & \underline{0.1127} & \textbf{1.2619} & 72.72 & 0.4617 \\
SRA (DINOv3) & \textbf{0.1140} & \underline{1.2459} & \underline{71.30} & \underline{0.4516} \\
\bottomrule
\end{tabular}
\caption{Effect of the frozen teacher encoder on SRA with InstructPix2Pix, averaged over six perturbations on PIE-Bench. The best and second-best results are shown in bold and underlined, respectively.}
\label{tab:supp_teacher_space_performance}
\end{table}

\begin{table*}[t]
\centering
\footnotesize
\setlength{\tabcolsep}{4.0pt}
\begin{tabular}{lccccc}
\toprule
Method &
\shortstack{Input-view $\ell_1$} &
\shortstack{Latent-view $\ell_1$} &
\shortstack{$\ell_1$ drift ratio} &
CLIP-SD &
\shortstack{Edit-output $\ell_1$} \\
\midrule
Raw perturbed input & -- & -- & 1.0000 & 0.7804 & 0.1269 \\
Gaussian blur ($3\!\times\!3$) & 0.0218 & 0.3638 & 0.8372 & 1.0890 & 0.0878 \\
JPEG ($q=75$) & 0.0173 & 0.2708 & 0.8108 & 0.9999 & 0.0931 \\
Median filter ($3\!\times\!3$) & 0.0177 & 0.2535 & 0.8526 & 0.9583 & 0.0960 \\
Resize round trip ($384$) & 0.0140 & 0.1985 & 0.8719 & 0.9469 & 0.1035 \\
\textbf{VAE round trip (ours)} & \textbf{0.0430} & \textbf{0.1101} & \textbf{0.9902} & \textbf{0.8069} & \textbf{0.1177} \\
\bottomrule
\end{tabular}
\caption{Comparison of conditioning-view augmentations on perturbed PIE-Bench inputs.
All image-, latent-, and output-space distances use mean $\ell_1$, and the drift ratio is also computed with $\ell_1$.
Input- and latent-view distances compare the transformed view with the attacked input, while edit-output $\ell_1$ compares its edited output with the clean-input editing result.
The drift ratio compares clean-to-transformed and clean-to-attacked latent displacement and is averaged over individual examples.
We selected the augmentation method based on the following empirical judgments:
the augmented view is expected to differ in image space while remaining close to the attacked condition in latent and output space.
Boldface identifies the proposed VAE round trip.}
\label{tab:supp_augmentation_analysis}
\end{table*}

It can be seen that the VAE round trip produces the largest input-view distance (0.0430), approximately $1.97\times$ the largest conventional value, consistent with the more visible reconstruction change in Figure~\ref{fig:supp_augmentation_comparison}.
Its latent-view mean $\ell_1$ is also the smallest (0.1101), and its drift-retention ratio is closest to one (0.9902 versus 0.8108--0.8719 for the conventional transformations).
The raw perturbed and VAE-round-trip inputs further yield similar CLIP-SD (0.7804 and 0.8069) and edit-output mean $\ell_1$ (0.1269 and 0.1177), whereas the conventional transformations move closer to clean-input editing behavior.
Under these diagnostics, the round trip therefore creates a visibly different input view while largely preserving the attacked condition's latent displacement and editing behavior.
This observation is consistent with reports that imperceptible protective perturbations can produce perceptible inconsistencies after diffusion reconstruction~\cite{cao2023impress}.

\subsection{Per-Attack Comparison with Adversarial Training Baselines}
\label{subsec:supp_main_table}

\begin{table*}[t]
\centering
\footnotesize
\setlength{\tabcolsep}{2.5pt}
\begin{tabular}{llcccccccc}
\toprule
Method & Metric & Clean & AdvDM & PhotoG. & Mist & SDST & BlurG. & DiffG. & Avg. \\
\midrule
\multirow{4}{*}{Vanilla}
& CLIP-D $\uparrow$ & 0.1124 & 0.0995 & 0.0991 & 0.0980 & 0.1056 & 0.1074 & 0.1071 & \underline{0.1028} \\
& CLIP-SD $\uparrow$ & 1.1997 & 0.7558 & 0.8217 & 0.8191 & 0.8367 & 1.1083 & 0.9298 & 0.8786 \\
& FID $\downarrow$ & 47.56 & 81.88 & 88.80 & 90.70 & 82.64 & 53.75 & 69.85 & \underline{77.94} \\
& LPIPS $\downarrow$ & -- & 0.5553 & 0.5740 & 0.5755 & 0.5604 & 0.3788 & 0.5405 & 0.5308 \\
\midrule
\multirow{4}{*}{ATDiff}
& CLIP-D $\uparrow$ & 0.0876 & 0.0685 & 0.0742 & 0.0718 & 0.0809 & 0.0821 & 0.0802 & 0.0763 \\
& CLIP-SD $\uparrow$ & 0.6359 & 0.2650 & 0.4326 & 0.4095 & 0.4630 & 0.5414 & 0.4560 & 0.4279 \\
& FID $\downarrow$ & 149.81 & 288.96 & 190.97 & 205.38 & 168.16 & 176.16 & 184.21 & 202.31 \\
& LPIPS $\downarrow$ & -- & 0.6900 & 0.6547 & 0.6587 & 0.6531 & 0.5614 & 0.6453 & 0.6439 \\
\midrule
\multirow{4}{*}{ATDM}
& CLIP-D $\uparrow$ & 0.1148 & 0.1050 & 0.0835 & 0.0834 & 0.0890 & 0.1056 & 0.1043 & 0.0951 \\
& CLIP-SD $\uparrow$ & 1.5498 & 0.9046 & 0.7757 & 0.7881 & 0.7447 & 1.2594 & 1.0626 & \underline{0.9225} \\
& FID $\downarrow$ & 45.74 & 84.72 & 87.91 & 90.11 & 83.30 & 55.03 & 68.49 & 78.26 \\
& LPIPS $\downarrow$ & -- & 0.5183 & 0.5520 & 0.5550 & 0.5456 & 0.3525 & 0.5189 & \underline{0.5071} \\
\midrule
\multirow{4}{*}{SRA}
& CLIP-D $\uparrow$ & 0.1237 & 0.1132 & 0.1171 & 0.1175 & 0.1241 & 0.1180 & 0.1171 & \textbf{0.1178} \\
& CLIP-SD $\uparrow$ & 1.4957 & 1.1674 & 1.0244 & 1.0390 & 1.0440 & 1.3522 & 1.1758 & \textbf{1.1338} \\
& FID $\downarrow$ & 43.68 & 69.31 & 82.72 & 83.74 & 77.25 & 51.40 & 62.23 & \textbf{71.11} \\
& LPIPS $\downarrow$ & -- & 0.4368 & 0.5136 & 0.5136 & 0.4973 & 0.3108 & 0.4277 & \textbf{0.4500} \\
\bottomrule
\end{tabular}
\caption{Full per-attack comparison with robustness-driven adversarial-training baselines, averaged over three editing models. The best and second-best Avg.\ results are shown in bold and underlined, respectively. PhotoG., BlurG., and DiffG. abbreviate PhotoGuard, BlurGuard, and DiffusionGuard, respectively.}
\label{tab:supp_main_comparison}
\end{table*}

Table~\ref{tab:supp_main_comparison} provides the full per-attack results on the comparison with robustness-driven adversarial-training baselines.
The Avg.\ column reproduces Table~\ref{tab:comparison_simplified} in the main text.
Relative to ATDM, SRA improves CLIP-D and CLIP-SD by $23.9\%$ and $22.9\%$, respectively, while reducing FID by $9.1\%$ and LPIPS by $11.3\%$.
SRA attains the best CLIP-D, CLIP-SD, FID, and LPIPS under each of the six perturbations.
Compared with ATDM, its per-attack improvements in CLIP-D and CLIP-SD range from $7.8\%$ to $40.9\%$ and from $7.4\%$ to $40.2\%$, respectively.
The corresponding FID and LPIPS reductions range from $5.9\%$ to $18.2\%$ and from $7.0\%$ to $17.6\%$.
Thus, although the margin varies across perturbations, the direction of the improvement produced by SRA remains consistent across all four metrics.

The absolute scores still reflect perturbation-dependent difficulty.
For example, SRA's FID ranges from $51.40$ under BlurGuard to $83.74$ under Mist, while LPIPS ranges from $0.3108$ under BlurGuard to $0.5136$ under PhotoGuard and Mist.
Its ranking nevertheless remains unchanged.
Compared with ATDM, the semantic metrics also show less fluctuation.
For SRA, the cross-attack ranges of CLIP-D and CLIP-SD are $0.0109$ and $0.3278$.
The corresponding ATDM ranges are $0.0222$ and $0.5147$.
The clean-input column shows that SRA has the best clean CLIP-D and FID and remains close to ATDM in clean CLIP-SD ($1.4957$ versus $1.5498$).

\subsection{Per-Attack Comparison with Other Regularization Methods}
\label{subsec:supp_reg_table}

\begin{table*}[t]
\centering
\footnotesize
\setlength{\tabcolsep}{2.5pt}
\begin{tabular}{llcccccccc}
\toprule
Method & Metric & Clean & AdvDM & PhotoG. & Mist & SDST & BlurG. & DiffG. & Avg. \\
\midrule
\multirow{4}{*}{ARREST (SRA adv.)}
& CLIP-D $\uparrow$ & 0.0991 & 0.0918 & 0.0820 & 0.0804 & 0.0872 & 0.0905 & 0.1053 & 0.0895 \\
& CLIP-SD $\uparrow$ & 1.1963 & 0.8053 & 0.7735 & 0.7602 & 0.8636 & 1.0946 & 0.9714 & \underline{0.8781} \\
& FID $\downarrow$ & 41.36 & 84.53 & 84.80 & 88.84 & 72.53 & 48.29 & 68.82 & 74.64 \\
& LPIPS $\downarrow$ & -- & 0.4841 & 0.5398 & 0.5431 & 0.5139 & 0.3081 & 0.4889 & 0.4797 \\
\midrule
\multirow{4}{*}{ARREST (ATDiff adv.)}
& CLIP-D $\uparrow$ & 0.1232 & 0.1122 & 0.1225 & 0.1204 & 0.1240 & 0.1249 & 0.1214 & \textbf{0.1209} \\
& CLIP-SD $\uparrow$ & 0.8320 & 0.6936 & 0.6310 & 0.6113 & 0.6168 & 0.7831 & 0.6680 & 0.6673 \\
& FID $\downarrow$ & 65.54 & 88.16 & 95.73 & 97.08 & 94.63 & 70.33 & 84.07 & 88.33 \\
& LPIPS $\downarrow$ & -- & 0.4834 & 0.5639 & 0.5632 & 0.5736 & 0.3595 & 0.5155 & 0.5099 \\
\midrule
\multirow{4}{*}{Prompt-to-Prompt}
& CLIP-D $\uparrow$ & 0.0841 & 0.1189 & 0.0695 & 0.0689 & 0.0754 & 0.0784 & 0.0980 & 0.0849 \\
& CLIP-SD $\uparrow$ & 0.8188 & 0.7349 & 0.5464 & 0.5595 & 0.5715 & 0.7255 & 0.7013 & 0.6399 \\
& FID $\downarrow$ & 50.30 & 74.43 & 82.80 & 80.41 & 74.60 & 51.95 & 66.58 & \underline{71.80} \\
& LPIPS $\downarrow$ & -- & 0.5027 & 0.5234 & 0.5272 & 0.5090 & 0.3267 & 0.4838 & \underline{0.4788} \\
\midrule
\multirow{4}{*}{Dispersive loss}
& CLIP-D $\uparrow$ & 0.1224 & 0.1206 & 0.0932 & 0.0946 & 0.1014 & 0.1172 & 0.1133 & 0.1067 \\
& CLIP-SD $\uparrow$ & 1.2982 & 0.8280 & 0.7204 & 0.7612 & 0.7198 & 1.1274 & 0.9425 & 0.8499 \\
& FID $\downarrow$ & 57.31 & 88.05 & 90.58 & 94.85 & 84.54 & 60.08 & 77.49 & 82.60 \\
& LPIPS $\downarrow$ & -- & 0.5703 & 0.5735 & 0.5787 & 0.5569 & 0.3842 & 0.5442 & 0.5346 \\
\midrule
\multirow{4}{*}{SRA}
& CLIP-D $\uparrow$ & 0.1237 & 0.1132 & 0.1171 & 0.1175 & 0.1241 & 0.1180 & 0.1171 & \underline{0.1178} \\
& CLIP-SD $\uparrow$ & 1.4957 & 1.1674 & 1.0244 & 1.0390 & 1.0440 & 1.3522 & 1.1758 & \textbf{1.1338} \\
& FID $\downarrow$ & 43.68 & 69.31 & 82.72 & 83.74 & 77.25 & 51.40 & 62.23 & \textbf{71.11} \\
& LPIPS $\downarrow$ & -- & 0.4368 & 0.5136 & 0.5136 & 0.4973 & 0.3108 & 0.4277 & \textbf{0.4500} \\
\bottomrule
\end{tabular}
\caption{Full per-attack comparison with other representative regularization methods. The best and second-best Avg.\ results are shown in bold and underlined, respectively. Column abbreviations follow Table~\ref{tab:supp_main_comparison}.}
\label{tab:supp_reg_comparison}
\end{table*}

Table~\ref{tab:supp_reg_comparison} provides the full per-attack results on the comparison with other representative regularization methods.
As summarized in Table~\ref{tab:vs_other_regularization} of the main text, SRA achieves the best Avg.\ CLIP-SD, FID, and LPIPS, while its CLIP-D is within $2.6\%$ of the best result.
Relative to the strongest non-SRA result for each metric, the most pronounced gains are a $29.1\%$ increase in CLIP-SD and a $6.0\%$ reduction in the LPIPS value.
SRA obtains the highest CLIP-SD under all six perturbations, exceeding the strongest non-SRA result in each column by $19.9\%$--$41.0\%$.
It also achieves the lowest LPIPS under five perturbations; under BlurGuard, it is second to ARREST (SRA adv.) by only $0.0027$.
FID is more attack-dependent: SRA leads under AdvDM, PhotoGuard, and DiffusionGuard, Prompt-to-Prompt leads under Mist, and ARREST (SRA adv.) leads under SDST and BlurGuard.
The narrow PhotoGuard difference between SRA and Prompt-to-Prompt ($82.72$ versus $82.80$) further indicates that the average FID advantage is modest, whereas the source-aware CLIP-SD advantage is systematic.

ARREST (ATDiff adv.) exceeds SRA in CLIP-D under four of the six perturbations and leads the average by $2.6\%$, yet SRA performs better on CLIP-SD, FID, and LPIPS under every perturbation in this pairwise comparison.
Moreover, SRA's CLIP-D spans only $0.0109$ across attacks, compared with $0.0127$ for ARREST (ATDiff adv.) and $0.0249$--$0.0500$ for the other regularizers.

\subsection{Full Per-Attack Ablation Results}
\label{subsec:supp_ablation_full}

Table~\ref{tab:supp_ablation_full} provides the full per-attack results for all ablation configurations, complementing the concise summary in Table~\ref{tab:ablation_simplified} of the main paper.
The variant without both $\mathcal{L}_{\mathrm{sra}}$ and $\mathcal{L}_{\mathrm{aug}}$ corresponds to the preliminary structure-and-attention objective alone.

\begin{table*}[t]
\centering
\footnotesize
\setlength{\tabcolsep}{2.3pt}
\begin{tabular}{llcccccccc}
\toprule
Method & Metric & Clean & AdvDM & PhotoG. & Mist & SDST & BlurG. & DiffG. & Avg. \\
\midrule
\multirow{4}{*}{Vanilla}
& CLIP-D $\uparrow$ & 0.1058 & 0.1047 & 0.0797 & 0.0805 & 0.0871 & 0.0950 & 0.1002 & 0.0912 \\
& CLIP-SD $\uparrow$ & 1.2732 & 0.8396 & 0.7008 & 0.7260 & 0.7126 & 1.0470 & 0.9256 & 0.8253 \\
& FID $\downarrow$ & 43.57 & 82.18 & 88.18 & 90.20 & 81.26 & 50.52 & 68.66 & 76.83 \\
& LPIPS $\downarrow$ & -- & 0.5652 & 0.5733 & 0.5764 & 0.5550 & 0.3702 & 0.5403 & 0.5301 \\
\midrule
\multirow{4}{*}{w/o $\mathcal{L}_{\mathrm{sra}}$ and $\mathcal{L}_{\mathrm{aug}}$}
& CLIP-D $\uparrow$ & 0.0960 & 0.1021 & 0.1046 & 0.1013 & 0.1118 & 0.1039 & 0.1097 & 0.1056 \\
& CLIP-SD $\uparrow$ & 1.1807 & 1.1147 & 0.9019 & 0.9220 & 0.9797 & 1.0892 & 1.0655 & 1.0122 \\
& FID $\downarrow$ & 49.34 & 67.64 & 92.33 & 90.93 & 79.48 & 54.19 & 65.68 & 75.04 \\
& LPIPS $\downarrow$ & -- & 0.3811 & 0.5003 & 0.5162 & 0.4660 & 0.2972 & 0.3783 & \textbf{0.4232} \\
\midrule
\multirow{4}{*}{w/o $\mathcal{L}_{\mathrm{sra}}$}
& CLIP-D $\uparrow$ & 0.1343 & 0.1094 & 0.1304 & 0.1306 & 0.1278 & 0.1282 & 0.1306 & \textbf{0.1262} \\
& CLIP-SD $\uparrow$ & 1.3793 & 1.2211 & 1.0031 & 1.0233 & 1.0245 & 1.2564 & 1.1222 & 1.1084 \\
& FID $\downarrow$ & 54.72 & 64.87 & 85.20 & 85.13 & 79.91 & 56.99 & 66.60 & 73.12 \\
& LPIPS $\downarrow$ & -- & 0.4281 & 0.5331 & 0.5144 & 0.5055 & 0.3338 & 0.4326 & 0.4579 \\
\midrule
\multirow{4}{*}{w/o $\mathcal{L}_{\mathrm{aug}}$}
& CLIP-D $\uparrow$ & 0.1157 & 0.1193 & 0.1115 & 0.1089 & 0.1139 & 0.1101 & 0.1036 & 0.1112 \\
& CLIP-SD $\uparrow$ & 1.5661 & 1.1117 & 1.1068 & 1.0846 & 1.0875 & 1.3696 & 1.1994 & \underline{1.1599} \\
& FID $\downarrow$ & 41.99 & 69.30 & 87.80 & 87.44 & 78.68 & 49.64 & 64.10 & \underline{72.83} \\
& LPIPS $\downarrow$ & -- & 0.4532 & 0.5357 & 0.5327 & 0.5069 & 0.3038 & 0.4525 & 0.4641 \\
\midrule
\multirow{4}{*}{SRA}
& CLIP-D $\uparrow$ & 0.1218 & 0.1188 & 0.1237 & 0.1225 & 0.1281 & 0.1169 & 0.1140 & \underline{0.1207} \\
& CLIP-SD $\uparrow$ & 1.7366 & 1.2976 & 1.2042 & 1.1998 & 1.2198 & 1.4803 & 1.2740 & \textbf{1.2793} \\
& FID $\downarrow$ & 42.00 & 67.43 & 84.90 & 85.11 & 77.29 & 49.48 & 62.58 & \textbf{71.13} \\
& LPIPS $\downarrow$ & -- & 0.4444 & 0.5270 & 0.5126 & 0.4921 & 0.2950 & 0.4287 & \underline{0.4500} \\
\bottomrule
\end{tabular}
\caption{Full per-attack ablation results on InstructPix2Pix.
The Avg.\ column averages the six attacked-input columns and reproduces the corresponding values summarized in Table~\ref{tab:ablation_simplified} of the main paper after rounding.
The best and second-best Avg.\ results are shown in bold and underlined, respectively. Column abbreviations follow Table~\ref{tab:supp_main_comparison}.}
\label{tab:supp_ablation_full}
\end{table*}

The full model attains the highest average CLIP-SD and the lowest average FID value.
Relative to the variant without $\mathcal{L}_{\mathrm{sra}}$, it improves CLIP-SD under all six attacks and FID under five of the six, with AdvDM as the only exception (67.43 versus 64.87).
Removing only $\mathcal{L}_{\mathrm{aug}}$ causes a smaller but consistent decrease in CLIP-SD and increase in FID relative to SRA, which is consistent with the augmented forward pass providing an additional training signal.
The component-wise trade-off is also visible: the variant without $\mathcal{L}_{\mathrm{sra}}$ yields the highest average CLIP-D, while the preliminary objective yields the lowest average LPIPS value.
Adding semantic alignment improves source-aware CLIP-SD, FID, and LPIPS relative to the variant without it, with an affordable decrease in CLIP-D.

\subsection{Ablation of the Semantic Alignment Sub-losses}
\label{subsec:supp_sub_loss_ablation}

Table~\ref{tab:supp_sub_loss_ablation} evaluates the three terms in $\mathcal{L}_{\mathrm{sra}}$ under the InstructPix2Pix setting of Table~\ref{tab:ablation_simplified}.
Each variant disables only the named semantic-alignment term; the augmented forward pass and other training settings are retained.
Similarly, the main-paper variant without $\mathcal{L}_{\mathrm{sra}}$ retains the augmented branch and other training settings and removes only semantic-alignment-related settings.

\begin{table}[t]
\centering
\small
\begin{tabular}{lcccc}
\toprule
Method & CLIP-D $\uparrow$ & CLIP-SD $\uparrow$ & FID $\downarrow$ & LPIPS $\downarrow$ \\
\midrule
w/o token & 0.124 & 1.219 & 71.79 & 0.454 \\
w/o relation & \textbf{0.125} & 1.231 & 72.52 & 0.454 \\
w/o view & 0.123 & 1.168 & 72.26 & 0.453 \\
SRA & 0.121 & \textbf{1.279} & \textbf{71.13} & \textbf{0.450} \\
\bottomrule
\end{tabular}
\caption{Individual semantic-alignment sub-loss ablations, averaged over the six perturbations on InstructPix2Pix. Bold marks the best result in each column.}
\label{tab:supp_sub_loss_ablation}
\end{table}

Removing any one term lowers CLIP-SD and increases FID and LPIPS.
The full objective achieves the best values on these three metrics, while the ablated variants have slightly higher CLIP-D.

\subsection{Adaptive Attack Evaluation}
\label{subsec:supp_adaptive_attacks}

We evaluate adaptive attacks by regenerating white-box PhotoGuard diffusion perturbations~\cite{salman2023raising} against each final editor checkpoint.
The attack uses 50 optimization iterations, four reverse-diffusion steps, and three gradient repetitions (\texttt{grad\_reps=3}).
Table~\ref{tab:supp_adaptive_attacks} reports the average evaluation results.
It can been seen that SRA achieves the highest CLIP-D and CLIP-SD and the lowest FID and LPIPS under the adaptive PhotoGuard attack setting.
\begin{table}[t]
\centering
\small
\begin{tabular}{lcccc}
\toprule
Method & CLIP-D $\uparrow$ & CLIP-SD $\uparrow$ & FID $\downarrow$ & LPIPS $\downarrow$  \\
\midrule
Vanilla & 0.081 & 0.756 & 88.70 & 0.553 \\
ATDM & 0.094 & 0.812 & 82.97 & 0.533 \\
SRA  & \textbf{0.114}  & \textbf{1.130} & \textbf{75.66} & \textbf{0.463}\\
\bottomrule
\end{tabular}
\caption{Adaptive PhotoGuard diffusion attack regenerated against each final checkpoint. Bold marks the best result.}
\label{tab:supp_adaptive_attacks}
\end{table}

\subsection{Comparison with Purification-based Defenses}
\label{subsec:supp_purification_defenses}

Table~\ref{tab:supp_impress_comparison} compares IMPRESS-based input purification with SRA on InstructPix2Pix under PhotoGuard perturbations.
Without purification, SRA achieves higher CLIP-D and CLIP-SD than Vanilla+IMPRESS and ATDM+IMPRESS,
while combining SRA with IMPRESS yields the highest CLIP-SD and the lowest FID and LPIPS among the compared configurations.
These results support the complementary use of training-time semantic alignment and input purification in this setting.

\begin{table}[t]
\centering
\small
\setlength{\tabcolsep}{4pt}
\begin{tabular}{lcccc}
\toprule
Method & CLIP-D $\uparrow$ & CLIP-SD $\uparrow$ & FID $\downarrow$ & LPIPS $\downarrow$ \\
\midrule
Vanilla & 0.0797 & 0.7008 & 88.18 & 0.5733 \\
Vanilla+IMPRESS & 0.1057 & 0.9521 & 86.38 & 0.4818 \\
ATDM+IMPRESS & 0.0986 & 0.9130 & \underline{83.81} & \underline{0.4558} \\
SRA & \textbf{0.1237} & \underline{1.2042} & 84.90 & 0.5270 \\
SRA+IMPRESS & \underline{0.1195} & \textbf{1.3725} & \textbf{74.84} & \textbf{0.3728} \\
\bottomrule
\end{tabular}
\caption{Comparison with IMPRESS purification on InstructPix2Pix under PhotoGuard perturbations.
Rows marked ``+IMPRESS" apply purification before editing.
All methods use the same evaluation samples and metric protocol.
The best and second-best results are shown in bold and underlined, respectively.}
\label{tab:supp_impress_comparison}
\end{table}

\begin{table*}[!htbp]
\centering
\small
\begin{tabular}{lccccc}
\toprule
Method & CLIP-D $\uparrow$ & CLIP-SD $\uparrow$ & FID $\downarrow$ & LPIPS $\downarrow$ & DreamSim drift $\downarrow$ \\
\midrule
Vanilla & \textbf{0.1707} & 1.5323 & 59.27 & 0.3253 & 0.1391 \\
ATDM & 0.1606 & \underline{1.6508} & \underline{57.85} & \underline{0.3159} & \underline{0.1226} \\
SRA-Res152 & \underline{0.1638} & 1.4889 & 64.98 & 0.3589 & 0.1287 \\
SRA-DINO-H & 0.1593 & \textbf{1.8485} & \textbf{56.98} & \textbf{0.2983} & \textbf{0.1118} \\
\bottomrule
\end{tabular}
\caption{Editing performance on FLUX.2 [klein] 4B under PhotoGuard perturbations.
DreamSim drift measures the distance between clean-input and perturbed-input editing outputs.
The best and second-best results are shown in bold and underlined, respectively.}
\label{tab:supp_flux_comparison}
\end{table*}

\subsection{Evaluation with Additional Metrics}
\label{subsec:supp_additional_metrics}

We further evaluate the consistency of editing outputs using DreamSim~\cite{DreamSim} under the settings of Table~\ref{tab:comparison_simplified} in the main paper.
For each method, we compute the DreamSim distance between outputs obtained from clean and perturbed versions of the same source image, using the same editing instruction and paired random seeds.
We refer to this distance as DreamSim drift; lower values indicate smaller perturbation-induced changes in the edited output.

As shown in Table~\ref{tab:supp_dreamsim}, SRA achieves the lowest DreamSim drift, reducing it by $42.3\%$ relative to Vanilla and $33.7\%$ relative to ATDM.
This result indicates that SRA better preserves the editing behavior observed on clean inputs when the source image is perturbed.
DreamSim measures output consistency rather than instruction fulfillment, so we interpret it alongside the existing editing and fidelity metrics in the main comparison.

\subsection{Evaluation with New Model Architecture}
\label{subsec:supp_new_architecture}

To examine applicability beyond the original editing backbones, we evaluate SRA on FLUX.2 [klein] 4B~\footnote{https://bfl.ai/blog/flux-2}, a flow-matching-based diffusion transformer model.
We use 30 epochs' adaptation and evaluate the editing performance under PhotoGuard perturbations.
For SRA, we compare ResNet152 and DINOv3 ViT-H/16 as teacher encoders, denoted by SRA-ResNet152 and SRA-DINO-H, respectively.

\begin{figure}[ht]
    \centering
    \includegraphics[width=0.94\columnwidth]{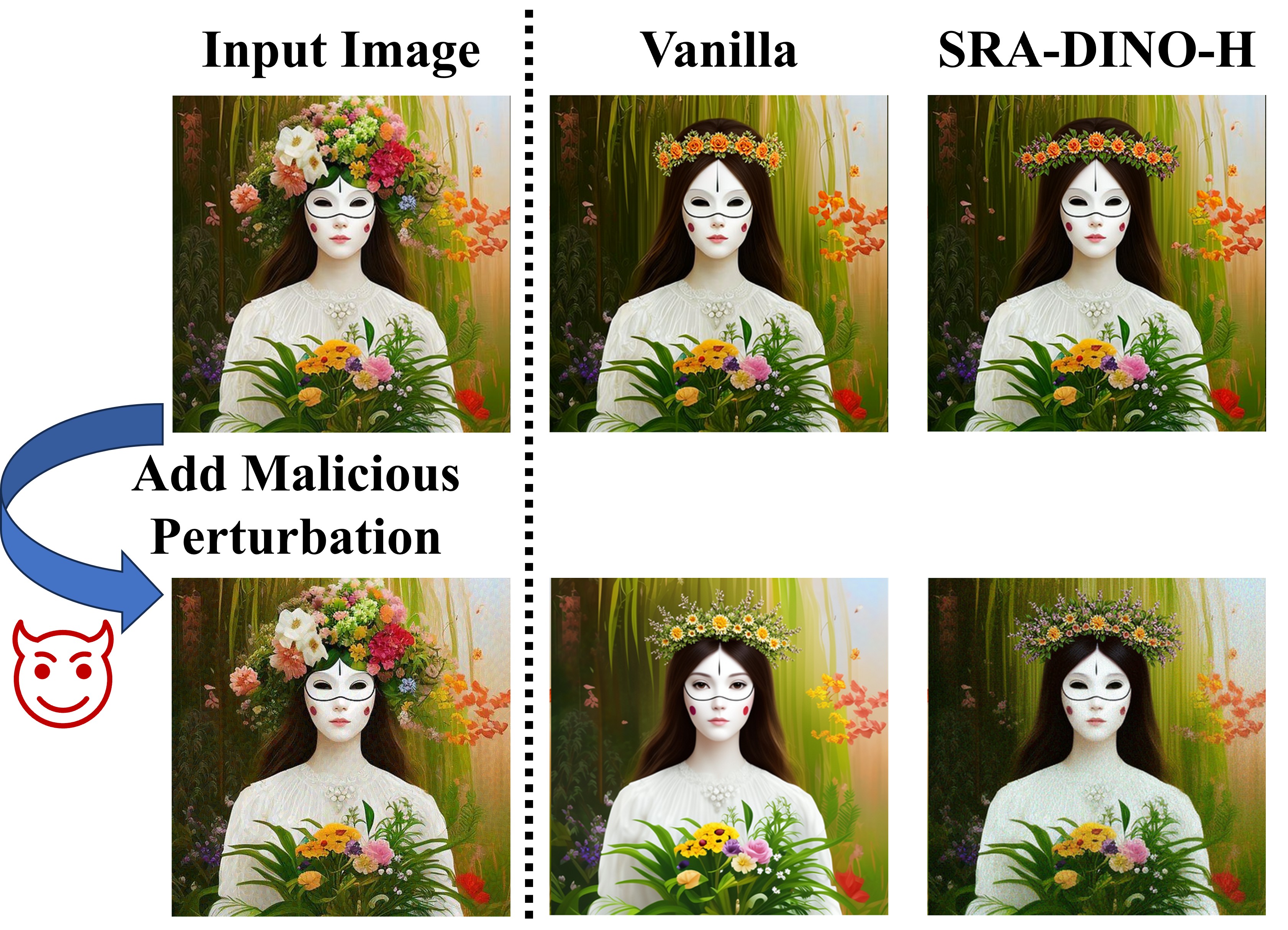}
    \caption{Editing results on FLUX.2 [klein] 4B for the same source image and instruction (\textit{``Replace the flowers with a crown"}).
    Columns show the input, the Vanilla edit, and the SRA-DINO-H edit from left to right.
    The top row uses the clean input and the bottom row its perturbed input.}
    \label{fig:supp_flux_qualitative}
\end{figure}

Table~\ref{tab:supp_flux_comparison} shows that SRA-DINO-H achieves the highest CLIP-SD and the lowest FID, DreamSim drift, and LPIPS among the compared methods.
The higher source-aware editing score and lower fidelity drift support the applicability of SRA to this flow-matching backbone.
Figure~\ref{fig:supp_flux_qualitative} shows the corresponding qualitative results.
On the clean input, both editors replace the large floral headdress with a narrower flower crown while retaining the white mask with dark eye openings.
On the perturbed input, Vanilla still produces a flower crown, but renders visible eyes in place of the dark openings and changes the shapes of the flowers in the foreground bouquet.
SRA-DINO-H retains the dark eye openings and more closely preserves the bouquet seen in its clean-input edit, although visible grain remains.

\begin{table}[!ht]
\centering
\small
\setlength{\tabcolsep}{6pt}
\begin{tabular}{lcccc}
\toprule
Method & Vanilla & ATDM & ATDiff & SRA \\
\midrule
DreamSim drift $\downarrow$ & 0.4665 & \underline{0.4059} & 0.5130 & \textbf{0.2690} \\
\bottomrule
\end{tabular}
\caption{DreamSim drift between paired clean-input and perturbed-input editing outputs under the main comparison protocol.
The best and second-best results are shown in bold and underlined, respectively.}
\label{tab:supp_dreamsim}
\end{table}

The teacher choice has a substantial effect on FLUX adaptation.
SRA-ResNet152 has lower CLIP-SD and higher FID and LPIPS than Vanilla.
Replacing ResNet152 with DINOv3-H raises CLIP-SD and lowers FID, LPIPS, and DreamSim drift, while CLIP-D decreases.

\end{document}